\documentclass[10pt,twocolumn,letterpaper]{article}

\usepackage[pagenumbers]{cvpr} 
\usepackage{graphicx}

\usepackage{microtype}

\usepackage{booktabs}   
\usepackage{makecell}   
\usepackage{pifont}     
\providecommand{\cmark}{\ding{51}}  
\providecommand{\xmark}{\ding{55}}  
\usepackage{pgfplots}
\pgfplotsset{compat=1.17}
\usepackage{tikz}
\usepackage{pgf-pie}
\usepackage[table]{xcolor}

\usepackage{colortbl}
\definecolor{cvprblue}{rgb}{0.21,0.49,0.74}
\usepackage[pagebackref,breaklinks,colorlinks,allcolors=cvprblue]{hyperref}
\usepackage{multirow}

\def\confName{CVPR}
\def\confYear{2027}

\title{CtrlCIR: Condition-Controlled Composed Image Retrieval}

\author{
Junyeong Jang \quad Chaeyoung Shin \quad Sangho Byeon \quad Seongwon Lee\thanks{Corresponding author.}\\
Kookmin University\\
{\tt\small \{junyoung0825, scy3316, pyeun08, sungonce\}@kookmin.kr}
}

\begin{document}

\maketitle
\raggedbottom

\begin{abstract}
We introduce condition-controlled composed image retrieval (CIR), giving users explicit control over what to keep and what to change. A concise modification text may not fully specify what the user wants to preserve or change, leaving the intended retrieval ambiguous. Yet standard CIR formulations provide neither explicit supervision for these preferences nor dedicated inputs through which users can specify them. To address these limitations, we construct CondCIR, a benchmark that consists of image–text queries annotated with explicit conditions and condition-dependent target sets. The conditions specify whether appearance, object, and background should be preserved or changed relative to the reference image. We then propose CtrlCIR, a framework that takes these conditions as explicit inputs, enabling fine-grained retrieval of images that satisfy both the requested modification and the specified conditions. CtrlCIR achieves strong retrieval performance on CondCIR and generalizes across various CIR benchmarks. It also outperforms CIR baselines trained and evaluated with the same conditions expressed in text, demonstrating the benefits of explicit condition modeling.
\end{abstract}

\section{Introduction}
\label{sec:intro}

Visual search requires a notion of relevance that reflects the user's goal. The same image may serve as an example of an object, an appearance, or a scene, and each use places different demands on the retrieved results~\cite{vaze2023genecis,zhang2024magiclens}. A reference image offers a compact way to communicate rich visual information, while language can specify how the desired result should differ from it. Composed image retrieval (CIR) brings these complementary inputs together~\cite{chen2020val,guo2018dialog,liu2021image,vo2019composing}, allowing users to refine a visual example through a concise modification without describing an entire target image.

\begin{figure}[t]
\centering
\includegraphics[width=\columnwidth]{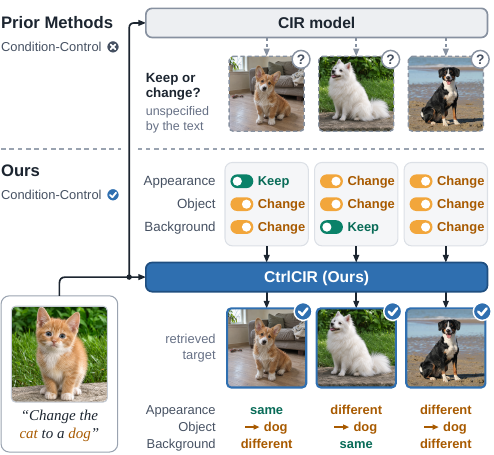}
\caption{Prior CIR models have no explicit control over visual elements that the text leaves unspecified. CtrlCIR takes controllable conditions on appearance, object, and background as explicit inputs, enabling retrieval that matches the user’s fine-grained intent.}
\label{fig1}
\end{figure}

The brevity that makes CIR convenient also leaves part of the user's intent implicit. A modification identifies a desired change, but does not necessarily specify which other properties should be preserved or changed. Consider a reference image of a cat and the instruction ``change the cat to a dog.'' The requested object replacement is clear, yet the instruction leaves the animal's color and the surrounding scene unresolved. Depending on the user's goal, retaining either property may be essential or undesirable. Figure~\ref{fig1} illustrates this limitation: conventional CIR lacks both a dedicated input for specifying these preferences and a mechanism for explicitly conditioning retrieval on them.

Conventional CIR offers limited support for resolving this ambiguity. Its supervision associates image--text queries with target images without separately specifying the additional preferences that make those targets appropriate. It therefore does not explicitly teach a model how the relevant target set should change when these preferences vary for the same image--text pair. At inference, users likewise have no dedicated input for specifying such requirements independently of the modification text. Supporting explicit control thus involves both the supervision used to learn retrieval and the inputs through which users express their intent.

To address these limitations, we introduce condition-controlled CIR, which makes preservation and modification requirements explicit during both learning and retrieval. Users specify Keep/Change conditions for appearance, object, and background relative to the reference image. These conditions complement the textual instruction, providing separate control over the elements it leaves unspecified while remaining consistent with the requested edit. The formulation retains the convenience of concise modification text while allowing users to specify more precisely how the retrieved images should relate to the reference.

To support this formulation, we introduce CondCIR, a benchmark that extends conventional CIR supervision with explicit preservation and modification conditions. CondCIR associates shared image--text queries with different condition settings and their corresponding targets, making explicit which targets are relevant under each setting. This provides supervision for learning how retrieval should respond to the user's conditions while fulfilling the requested textual modification.

Building on CondCIR, we propose CtrlCIR, a retrieval framework that takes the conditions as explicit inputs to guide retrieval. To reflect the conditions in what is retrieved, CtrlCIR injects them into visual feature extraction rather than appending them to the text. The Text-aware Condition Encoder (TCE) encodes the specified requirements in the context of the modification text, producing condition tokens. The Condition-guided Query Modulator (CQM) then uses these tokens to modulate learnable queries through a residual cross-attention update, guiding visual feature extraction according to the user's requirements. A bidirectional multi-positive contrastive objective aligns each query with its annotated compatible targets and each target with its compatible queries. Together, these components enable fine-grained retrieval that satisfies both the requested edit and the specified conditions.

A natural alternative is to express the same requirements through additional text. To assess the benefit of explicit condition modeling, we train and evaluate conventional CIR baselines with textual versions of the same conditions. CtrlCIR outperforms these baselines on CondCIR and generalizes across various CIR benchmarks without benchmark-specific training. These comparisons support the benefit of modeling preservation and modification requirements explicitly, beyond making the same information available through language.

Our contributions are summarized as follows:

\begin{itemize}

\item We introduce condition-controlled CIR, a new task formulation that supplements reference images and modification texts with explicit conditions specifying which visual elements should be preserved or changed.

\item We construct CondCIR, a benchmark that associates shared image--text queries with different condition settings and corresponding sets of verified targets, supporting the learning and evaluation of condition-controlled retrieval.

\item We propose CtrlCIR, a framework that uses text-aware condition encoding and condition-guided query modulation to enable fine-grained retrieval according to the user's requirements.

\item We demonstrate strong retrieval performance on CondCIR and generalization across various CIR benchmarks, including improvements over baselines trained and evaluated with the same conditions expressed in text.

\end{itemize}

\section{Related Work}
\label{sec:related_work}

\subsection{Composed Image Retrieval}
\label{sec:related_cir}

Early CIR methods learn to fuse the reference image and the modification text: TIRG~\cite{vo2019composing} modulates image features with the text through gated residual connections, VAL~\cite{chen2020val} applies visiolinguistic attention, and ARTEMIS~\cite{delmas2022artemis} matches the text to the target image. Building on CLIP~\cite{radford2021clip} and BLIP-2~\cite{li2023blip2}, CLIP4Cir~\cite{baldrati2022conditioned} and Combiner~\cite{baldrati2022combiner} fuse pretrained CLIP features with a learned combiner network, and later methods adopt sentence-level prompts~\cite{bai2024sprc} and improve training with bi-directional learning, hard negatives, and noisy-triplet handling~\cite{liu2024biblip4cir,kwak2025qure,li2025tme,tian2025ccin}. Zero-shot methods map the reference image to pseudo-word tokens~\cite{saito2023pic2word,baldrati2023searle,gu2024lincir,agnolucci2025isearle} or edit its caption with a language model~\cite{karthik2024cirevl}. However, these methods infer the intent from the image and the short text alone, leaving unmentioned elements such as appearance, object, and background to implicit assumptions. PrediCIR~\cite{tang2025predicir} and DiffComp~\cite{zhang2026diffcomp} infer the missing information inside the model, so users cannot steer it. We instead take explicit conditions on whether each visual element is preserved or modified as a separate input.

\subsection{Composed Image Retrieval Datasets}
\label{sec:related_datasets}

FashionIQ~\cite{wu2021fashion} and CIRR~\cite{liu2021image} established CIR evaluation with a single annotated target per query, and CIRCO~\cite{baldrati2023searle} extends it with multiple annotated targets. MA-CIR~\cite{byun2025macir} evaluates multimodal arithmetic, and synthesized triplets~\cite{gu2024compodiff,zhang2024magiclens,levy2024lasco,li2025cirhs} scale up the training data. Closer to our setting, GeneCIS~\cite{vaze2023genecis}, building on conditional similarity~\cite{veit2017csn}, defines separate tasks for focusing on and changing an attribute and an object, and OACIRR~\cite{yang2026referential} requires preserving the reference instance, both performing conditional retrieval. In both, however, each query reflects a single condition fixed by its task, so they cannot teach or evaluate how valid targets change as the user's intent varies for a given reference and text. CondCIR instead lets users express their intent through multiple explicit conditions over appearance, object, and background given as a separate input, with verified targets for every condition setting.

\begin{figure*}[t]
  \centering
  \includegraphics[width=\textwidth]{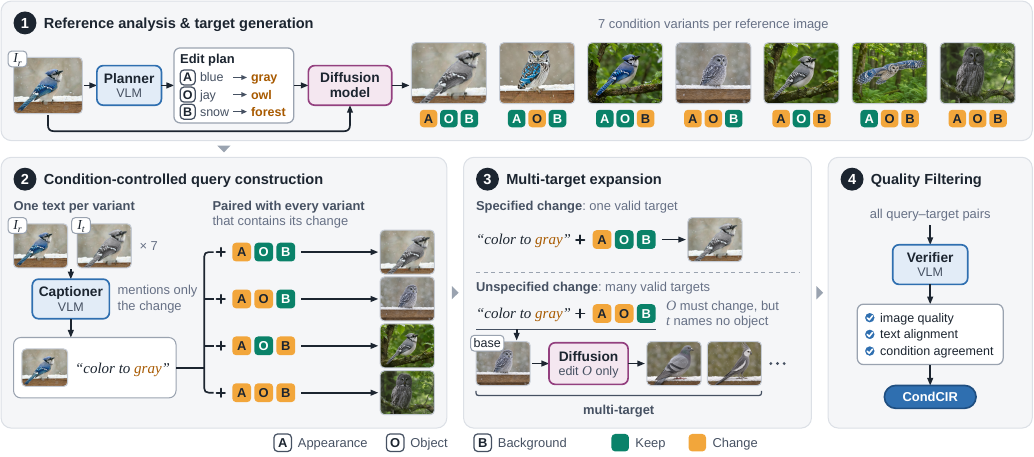}
  \caption{Overview of CondCIR construction. The four-stage pipeline combines target generation, condition-aware query construction, multi-target expansion, and verification, producing queries with explicit conditions on whether appearance, object, and background are preserved or modified, each paired with validated positive targets.}
  \label{fig:2}
\end{figure*}

\section{CondCIR: Condition-Aware CIR benchmark}
\label{sec:condcir}

\subsection{Overview}
\label{sec:condcir_overview}

Condition-aware CIR requires data in which the same image--text pair leads to different targets depending on the explicit conditions the user specifies. To build such data, we construct CondCIR by first generating targets with a diffusion model, which gives us control over which of appearance, object, and background are preserved or modified, and then deriving the queries from the generated targets.

Each query is a triplet $q=(I_r,t,\mathbf{c})$, where $I_r$ is the reference image, $t$ is the modification text, and $\mathbf{c}=(c_A,c_O,c_B)$ specifies the conditions on appearance (surface attributes of the focal object, such as color, texture, and material), object (the focal object’s identity, independent of appearance), and background (the specific surrounding scene). Each condition takes a value in $\{\mathrm{K},\mathrm{C}\}$, indicating that the element is preserved (Keep) or changed (Change) relative to $I_r$. An axis that $t$ explicitly modifies must be set to Change. We call it a specified change, and a Change axis that $t$ does not mention an unspecified change.

\subsection{Construction Pipeline}
\label{sec:condcir_pipeline}

We construct CondCIR with an automatic pipeline that generates the targets first and derives the queries from them afterwards. The pipeline has four steps: reference analysis and target generation, condition-controlled query construction, multi-target expansion, and quality filtering. A vision-language model (VLM) serves as the Planner, Captioner, and Verifier, and a diffusion model generates the targets. The overall pipeline is illustrated in Figure~\ref{fig:2}.

\subsubsection{Reference Analysis and Target Generation}
\label{sec:condcir_stage1}

To obtain a target for every condition combination, we generate them directly from the reference by editing only the intended axes. The Planner first decomposes $I_r$ into its focal object, appearance, and background, and plans an edit for each of these three axes. A diffusion model~\cite{bfl2026flux2klein} then applies the planned edits selectively: for each of the seven combinations of K (Keep) and C (Change) over the three axes, it edits the axes marked C and preserves those marked K. The all-K combination is excluded, since it would only reproduce $I_r$. This stage thus yields seven variants per reference image, each realizing a distinct condition combination.

\subsubsection{Condition-aware Query Construction}
\label{sec:condcir_stage2}

To let a single modification text lead to different targets depending on the conditions, we derive the queries from the generated variants. For each variant, the Captioner writes a concise text $t$ that mentions only the axes modified in that variant. Because $t$ says nothing about the other axes, it is equally valid for any variant that modifies them in addition, so we pair $t$ with its own variant and with every variant that modifies at least the axes mentioned in $t$. Each pairing forms a query $q=(I_r,t,\mathbf{c})$ whose conditions follow from the variant: the axes mentioned in $t$ are specified changes, the other axes modified in the variant are unspecified changes, and the remaining axes are set to K. The variant in the pairing serves as the target of $q$. This stage thus yields queries in which a single text appears under different conditions, each with its corresponding target.

\subsubsection{Multi-target Expansion}
\label{sec:condcir_stage3}

To reflect that a query can have many valid targets, we expand a generated target into multiple targets where the conditions leave the outcome open. An axis marked K requires the target to retain that element of $I_r$, and a specified change requires it to reflect the modification mentioned in $t$. An unspecified change, in contrast, only requires the element to differ from $I_r$ without determining how, so many different images are equally valid targets. We therefore expand a query with unspecified changes into a multi-target query: for each unspecified change, the Planner proposes $r$ distinct edits for that axis, and each is applied independently to the target, editing only that axis. The original target and the edited images, together with the images generated for other queries of the same reference, form the candidate positives of the query.

\begin{table}[t]
    \centering
    \scriptsize
    \setlength{\tabcolsep}{3pt}
    \renewcommand{\arraystretch}{1.1}
    \caption{Comparison with existing CIR benchmarks. Conditional Retrieval: retrieval that must satisfy a specific condition on the reference. Multi-target: multiple targets per query. Composable Conditions: several visual axes combined within a query. Controllability: users can vary the condition for a given query.}
    \label{tab:1}
    \resizebox{\columnwidth}{!}{%
    \begin{tabular}{@{}lcccccccc@{}}
        \toprule
        \shortstack{Benchmark} & \shortstack{\#Queries} & \shortstack{Train} & \shortstack{Eval}
        & \shortstack{Conditional\\Retrieval}
        & \shortstack{Multi-\\target}
        & \shortstack{Composable\\Conditions}
        & \shortstack{Control-\\lability} \\
        \midrule
        CIRR~\cite{liu2021image}          & 36.6K  & \cmark & \cmark & \xmark & \xmark & \xmark & \xmark \\
        FashionIQ~\cite{wu2021fashion}    & 30.1K  & \cmark & \cmark & \xmark & \xmark & \xmark & \xmark \\
        CIRCO~\cite{baldrati2023searle}   & 1.0K   & \xmark & \cmark & \xmark & \cmark & \xmark & \xmark \\
        MA-CIR~\cite{byun2025macir}       & 1.9K   & \xmark & \cmark & \xmark & \xmark & \xmark & \xmark \\
        GeneCIS~\cite{vaze2023genecis}    & 8.0K   & \xmark & \cmark & \cmark & \xmark & \xmark & \xmark \\
        OACIRR~\cite{yang2026referential} & 161K   & \cmark & \cmark & \cmark & \xmark & \xmark & \xmark \\
        \midrule
        CondCIR & 103.6K & \cmark & \cmark & \cmark & \cmark & \cmark & \cmark \\
        \bottomrule
    \end{tabular}%
    }
\end{table}

\subsubsection{Quality Filtering}
\label{sec:condcir_stage4}

To ensure that every positive truly satisfies its query, the Verifier examines the candidates in terms of image quality, textual alignment, and condition agreement. Low-quality images are discarded, and each remaining candidate becomes a positive of a query only if it reflects the modification text $t$ and agrees with the conditions $\mathbf{c}$ relative to $I_r$, where any clear modification is accepted for an unspecified change. The accepted targets form the positive set $\mathcal{P}(q)$, and queries left without any target are discarded. The evaluation gallery consists of the 24.3K verified images generated from all evaluation references, and each reference, with its images and queries, is assigned entirely to either the training or the evaluation split. This stage thus yields the final CondCIR, consisting of 96.6K training and 7.0K evaluation queries.

\subsection{Comparison with Existing Benchmarks}
\label{sec:condcir_stats}

Table~\ref{tab:1} compares CondCIR with existing CIR benchmarks. Among them, GeneCIS~\cite{vaze2023genecis} and OACIRR~\cite{yang2026referential} perform conditional retrieval, yet the condition is fixed by the task and each query reflects only one, with a single target. CIRCO~\cite{baldrati2023searle} provides multiple targets per query but uses no condition. In contrast, CondCIR performs conditional retrieval with multiple targets, composes conditions over appearance, object, and background within a query, and lets users vary them for the same query. It is the only benchmark that satisfies all four properties.

\subsection{\texorpdfstring{CondCIR$_{\mathrm{T}}$}{CondCIR-T}}
\label{sec:condcir_t}

Existing CIR models have no input for conditions. To train and evaluate them with the same information as CtrlCIR, we construct CondCIR$_{\mathrm{T}}$, a verbalized version of CondCIR in which the condition on each axis is converted into a fixed sentence appended to the modification text, e.g., ``Preserve the same background.'' The images, targets, and positive sets are identical to those of CondCIR, so the two versions differ only in how the conditions are given. The full list of sentences is in the supplementary material.

\section{CtrlCIR: Condition-Controlled CIR Model}
\label{sec:method}

\subsection{Problem Definition and Overview}
\label{sec:method_overview}

\begin{figure*}[t]
  \centering
  \includegraphics[width=\textwidth]{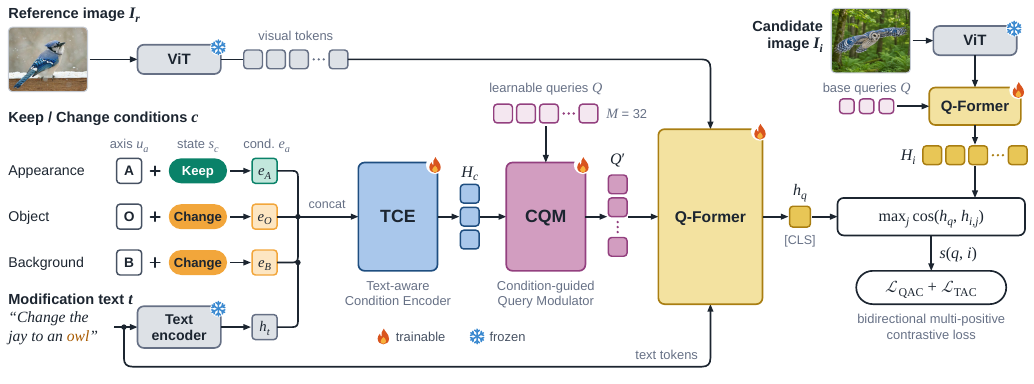}
\caption{Overview of CtrlCIR. The TCE and CQM turn the explicit conditions and the modification text into modulated queries that guide a Q-Former, trained with a bidirectional multi-positive contrastive loss.}
  \label{fig3}
\end{figure*}

Given a condition-controlled query $q=(I_r,t,\mathbf{c})$ and a gallery of candidate images, the model retrieves the verified targets $\mathcal{P}(q)$ that match both the requested modification $t$ and the explicit conditions $\mathbf{c}$. To let users steer retrieval through the conditions while keeping the modification text concise, CtrlCIR takes the conditions as an input separate from the text and reflects them in the features extracted from the reference image. The Text-aware Condition Encoder (TCE) encodes the conditions in the context of the text into condition tokens, and the Condition-guided Query Modulator (CQM) uses them to modulate a set of learnable queries, which then guide a Q-Former~\cite{li2023blip2} to extract condition-relevant features. Since a query may have multiple valid targets and a target may be valid for multiple queries, we train the model with multi-positive contrastive losses in both directions. The overall pipeline is shown in Figure~\ref{fig3}.

\subsection{Text-aware Condition Encoder (TCE)}
\label{sec:tce}

To enable condition-controlled retrieval, the explicit conditions must be translated into a representation the model can act on. Since the same condition can call for different outcomes depending on the modification, the TCE builds this representation from both the conditions and the text. Specifically, each condition $c_a\in\{\mathrm{K},\mathrm{C}\}$ on axis $a\in\{A,O,B\}$ is embedded as the sum of an axis embedding $u_a\in\mathbb{R}^{d}$ and a state embedding $s_{a,c_a}\in\mathbb{R}^{d}$, where $d=768$ is the feature dimension shared by all embeddings and every axis has its own embeddings for K and C:
\begin{equation}
e_a = \mathrm{LN}\big(u_a + s_{a,c_a}\big).
\label{eq:cond_emb}
\end{equation}
The modification text is encoded by a frozen text encoder $E_t$ (BERT-base-uncased~\cite{devlin2019bert}) and mean-pooled into a sentence embedding $h_t=\mathrm{LN}(\mathrm{MeanPool}(E_t(t)))\in\mathbb{R}^{d}$. The TCE then concatenates the three condition embeddings with $h_t$ and maps them with an MLP to $N_c=3$ condition tokens:
\begin{equation}
H_c = \mathrm{MLP}\big(\mathrm{Concat}(e_A, e_O, e_B, h_t)\big)\in\mathbb{R}^{N_c\times d}.
\label{eq:tce}
\end{equation}

\subsection{Condition-guided Query Modulator (CQM)}
\label{sec:cqm}

To reflect the conditions in retrieval, the CQM modulates $M=32$ learnable query tokens $Q\in\mathbb{R}^{M\times d}$, shared across samples, with the condition tokens through cross-attention~\cite{vaswani2017attention} with a residual connection:
\begin{equation}
Q' = Q + \alpha\,\mathrm{CrossAttn}(Q, H_c, H_c),
\label{eq:cqm}
\end{equation}
where $Q$ provides the attention queries, $H_c$ provides the keys and values. The residual form keeps $Q'$ close to the shared queries $Q$ while reflecting the current text and conditions, so the modulated queries guide how visual features are extracted from the reference image.

\subsection{Multimodal Retrieval and Scoring}
\label{sec:retrieval_scoring}

To retrieve targets that satisfy both the modification and the conditions, the query and the candidate images must be embedded in a shared space where they can be compared. A frozen visual encoder $E_v$ extracts visual tokens from the reference image, and a Q-Former $F$ takes these tokens, the modulated queries $Q'$, and the modification text, with its \texttt{[CLS]} output serving as the query representation:
\begin{equation}
h_q = F\big(E_v(I_r), Q', t\big)_{\mathrm{cls}}\in\mathbb{R}^{d}.
\label{eq:query_emb}
\end{equation}
The text thus contributes through two paths: its sentence embedding shapes the queries through the TCE, and its tokens are fused with the visual tokens inside $F$. A candidate image $I_i$ is encoded by the same $E_v$ and $F$ with the base queries $Q$, without text or conditions, which gives $M$ vectors $H_i=F(E_v(I_i),Q)\in\mathbb{R}^{M\times d}$ with rows $h_{i,j}$. The score is the best cosine similarity between the query representation and these vectors:
\begin{equation}
s(q,i)=\max_{1\le j\le M}\,\cos\big(h_q, h_{i,j}\big).
\label{eq:score}
\end{equation}
Since candidate representations do not depend on the query, they can be precomputed at inference, and candidates are ranked by $s(q,i)$.

\subsection{Bidirectional Multi-Positive Loss}
\label{sec:training_objective}

Since a query may have multiple valid targets and a target may be valid for multiple queries, we align every compatible query--target pair in both directions. Let $\mathcal{B}$ be the queries in a batch, $\mathcal{T}=\bigcup_{q\in\mathcal{B}}\mathcal{P}(q)$ the targets in the batch, and $\tau$ a temperature. We use two multi-positive contrastive losses~\cite{oord2018cpc,khosla2020supcon} anchored on the query and the target, respectively, each averaging over the positives of its anchor.

\noindent\textbf{Query-anchored loss.}
For a query $q$, each positive $p\in\mathcal{P}(q)$ is contrasted against the negatives $\mathcal{N}(q)=\mathcal{T}\setminus\mathcal{P}(q)$, excluding the other positives of $q$ from the denominator:
\begin{align}
\ell^{\mathrm{QAC}}_{qp} &= -\log\frac{\exp(s(q,p)/\tau)}{\sum_{k\in\{p\}\cup\mathcal{N}(q)}\exp(s(q,k)/\tau)}, \notag\\
\mathcal{L}_{\mathrm{QAC}} &= \frac{1}{|\mathcal{B}|}\sum_{q\in\mathcal{B}}\frac{1}{|\mathcal{P}(q)|}\sum_{p\in\mathcal{P}(q)}\ell^{\mathrm{QAC}}_{qp}.
\label{eq:qac}
\end{align}

\noindent\textbf{Target-anchored loss.}
Symmetrically, for a target $p$, the positives are the queries $\mathcal{B}^{+}(p)=\{q\in\mathcal{B}\mid p\in\mathcal{P}(q)\}$ and the negatives are $\mathcal{N}(p)=\mathcal{B}\setminus\mathcal{B}^{+}(p)$:
\begin{align}
\ell^{\mathrm{TAC}}_{qp} &= -\log\frac{\exp(s(q,p)/\tau)}{\sum_{k\in\{q\}\cup\mathcal{N}(p)}\exp(s(k,p)/\tau)}, \notag\\
\mathcal{L}_{\mathrm{TAC}} &= \frac{1}{|\mathcal{T}|}\sum_{p\in\mathcal{T}}\frac{1}{|\mathcal{B}^{+}(p)|}\sum_{q\in\mathcal{B}^{+}(p)}\ell^{\mathrm{TAC}}_{qp}.
\label{eq:tac}
\end{align}
The final objective is $\mathcal{L}=\mathcal{L}_{\mathrm{QAC}}+\mathcal{L}_{\mathrm{TAC}}$.

\section{Experiments}




\subsection{Implementation Details}
\label{sec:implementation_details}

\textbf{CondCIR benchmark.} The Planner, Captioner, and Verifier are all implemented with Qwen3-VL-30B-A3B-Instruct~\cite{bai2025qwen3vl}, and FLUX.2-klein-9B~\cite{bfl2026flux2klein} serves as the diffusion model for target generation and editing. We use $r=3$ alternatives for each unspecified change in Section~\ref{sec:condcir_stage3}.

\noindent\textbf {CtrlCIR model.} We use the Q-Former from BLIP-2~\cite{li2023blip2} for both the multimodal query encoding and target image encoding branches, which share weights, with CLIP~\cite{radford2021clip} ViT-L/14 as the shared visual backbone. We train the model for 15 epochs with a batch size of 128 using the AdamW optimizer~\cite{loshchilov2019adamw} with a weight decay of 0.05. The learning rate is $10^{-5}$ for the Q-Former-based branches and $10^{-4}$ for the condition embeddings, TCE, and CQM. The temperature $\tau$ is a learnable scalar clamped to $[0.01, 0.2]$. Training is performed on a single NVIDIA L40S GPU.

\subsection{Quantitative Evaluation}
\label{sec:quantitative_evaluation}

\subsubsection{Experimental Setup}

\noindent\textbf{Evaluation benchmarks.} To evaluate whether CtrlCIR exploits multiple conditions simultaneously during retrieval, we use the CondCIR evaluation set, where each query combines conditions over appearance, object, and background. To verify that condition-based retrieval also works on existing benchmarks with their own distinctive characteristics, we evaluate on OACIRR~\cite{yang2026referential}, which requires retrieving the same instance as the reference object, GeneCIS~\cite{vaze2023genecis}, which asks the model to focus on or change an attribute or object, and MA-CIR~\cite{byun2025macir}, which targets multimodal arithmetic with reference and target images sharing the same background. Finally, to verify that condition-based retrieval remains useful even without such characteristics, we evaluate on the general benchmarks CIRR~\cite{liu2021image} and FashionIQ~\cite{wu2021fashion}.

\noindent\textbf{Comparison protocol.} CtrlCIR takes explicit conditions as input, but existing benchmarks do not provide them. We therefore derive them with a VLM~\cite{bai2025qwen3vl}, which receives the triplet of reference image, modification text, and target image of each query and determines whether the target preserves or modifies appearance, object, and background relative to the reference. For the CIRR test set, whose targets are not public, the VLM sees only the reference image and the text, and axes it cannot determine are set to K.

A natural alternative to explicit conditions is to express the same requirements through additional text. To assess the benefit of explicit condition modeling, we therefore train and evaluate conventional CIR baselines with textual versions of the same conditions. On CondCIR, all existing methods are evaluated on CondCIR$_{\mathrm{T}}$, and those with training are trained on it as well. On the other benchmarks, SPRC~\cite{bai2024sprc}, QuRe~\cite{kwak2025qure}, and TME~\cite{li2025tme} receive the derived conditions verbalized in the same format as CondCIR$_{\mathrm{T}}$, whereas CtrlCIR receives them as explicit inputs. Every model thus has access to identical condition information, so the comparison isolates how that information is given, beyond making it available through language. The remaining methods use the modification text only. All compared methods use the CLIP ViT-L/14 visual backbone.

\begin{table}[t]
    \centering
    \scriptsize
    \setlength{\tabcolsep}{3pt}
    \renewcommand{\arraystretch}{1.1}
    \caption{Results on the CondCIR evaluation set (\%). mAP$_{s}$ is subset mAP. Avg is the mean of the three metrics in each group, and Overall is the mean of all six. Best and second-best are in \textbf{bold} and \underline{underlined}.}
    \label{tab:main_results}
    \resizebox{\columnwidth}{!}{%
    \begin{tabular}{@{}llccccccccc@{}}
        \toprule
        & & \multicolumn{4}{c}{mAP@$K$} & \multicolumn{4}{c}{mAP$_{s}$@$K$} & \\
        \cmidrule(lr){3-6} \cmidrule(lr){7-10}
        Method & Train dataset & 5 & 10 & 25 & Avg & 1 & 2 & 3 & Avg & Overall \\
        \midrule
        \multicolumn{11}{c}{\textit{Evaluation: CondCIR$_{\mathrm{T}}$(modification text + verbalized conditions)}} \\
        \midrule
        CompoDiff~\cite{gu2024compodiff} & SynthTriplets18M & 26.28 & 27.65 & 28.48 & 27.47 & 29.28 & 34.85 & 39.97 & 34.70 & 31.08 \\
        Pic2Word~\cite{saito2023pic2word}  & CC3M & 37.60 & 39.32 & 40.21 & 39.04 & 33.19 & 39.37 & 44.75 & 39.10 & 39.07 \\
        LinCIR~\cite{gu2024lincir}    & CC3M & 40.91 & 42.81 & 43.72 & 42.48 & 37.18 & 43.47 & 49.19 & 43.28 & 42.88 \\
        SEARLE-XL~\cite{baldrati2023searle} & ImageNet1K & 38.79 & 40.57 & 41.45 & 40.27 & 33.20 & 39.55 & 45.06 & 39.27 & 39.77 \\
        MagicLens-L~\cite{zhang2024magiclens} & MagicLens & 40.90 & 42.52 & 43.32 & 42.24 & 44.21 & 50.62 & 56.89 & 50.57 & 46.41 \\
        \arrayrulecolor{gray!60}\cmidrule{1-11}\arrayrulecolor{black}
        \multirow{2}{*}{SPRC~\cite{bai2024sprc}} & CIRR
            & 48.99 & 50.69 & 51.45 & 50.38 & 44.89 & 51.82 & 58.17 & 51.63 & 51.00 \\
            & CondCIR$_{\mathrm{T}}$
            & 73.94 & 75.04 & 75.40 & 74.79 & \underline{68.10} & \underline{72.30} & \underline{77.89} & \underline{72.76} & \underline{73.78} \\
        \arrayrulecolor{gray!60}\cmidrule{1-11}\arrayrulecolor{black}
        \multirow{2}{*}{QuRe~\cite{kwak2025qure}} & CIRR
            & 48.94 & 50.64 & 51.42 & 50.33 & 41.80 & 49.18 & 55.44 & 48.81 & 49.57 \\
            & CondCIR$_{\mathrm{T}}$
            & \underline{74.78} & \underline{75.97} & \underline{76.20} & \underline{75.65} & 64.60 & 69.42 & 75.25 & 69.76 & 72.70 \\
        \arrayrulecolor{gray!60}\cmidrule{1-11}\arrayrulecolor{black}
        \multirow{2}{*}{TME~\cite{li2025tme}} & CIRR
            & 49.66 & 51.34 & 52.07 & 51.02 & 44.64 & 51.56 & 57.84 & 51.35 & 51.19 \\
            & CondCIR$_{\mathrm{T}}$
            & 70.96 & 72.21 & 72.65 & 71.94 & 64.51 & 69.47 & 75.18 & 69.72 & 70.83 \\
        \midrule
        \multicolumn{11}{c}{\textit{Evaluation: CondCIR(modification text + explicit conditions)}} \\
        \midrule
        \textbf{CtrlCIR (Ours)} & CondCIR
            & \textbf{79.02} & \textbf{79.97} & \textbf{80.23} & \textbf{79.74} & \textbf{77.61} & \textbf{80.20} & \textbf{83.85} & \textbf{80.55} & \textbf{80.15} \\
        \bottomrule
    \end{tabular}%
    }
\end{table}

\begin{table}[t]
    \centering
    \scriptsize
    \setlength{\tabcolsep}{2pt}
    \renewcommand{\arraystretch}{1.1}
    \caption{Results on OACIRR (\%). R@1 and R$_{id}$@1 are reported for each of the four domains. Best and second-best are in \textbf{bold} and \underline{underlined}.}
    \label{tab:oacirr_results}
    \resizebox{\columnwidth}{!}{%
    \begin{tabular}{@{}llccccccccc@{}}
        \toprule
        & & \multicolumn{2}{c}{Fashion} & \multicolumn{2}{c}{Car} & \multicolumn{2}{c}{Product} & \multicolumn{2}{c}{Landmark} & \\
        \cmidrule(lr){3-4} \cmidrule(lr){5-6} \cmidrule(lr){7-8} \cmidrule(lr){9-10}
        Method & Train dataset & R@1 & R$_{id}$@1 & R@1 & R$_{id}$@1 & R@1 & R$_{id}$@1 & R@1 & R$_{id}$@1 & Avg \\
        \midrule
        \multicolumn{11}{c}{\textit{Evaluation: only modification text}} \\
        \midrule
        Pic2Word~\cite{saito2023pic2word}     & CC3M & 11.15 & 14.98 & 4.07 & 12.07 & 13.66 & 45.95 & 20.99 & \textbf{55.98} & 22.36 \\
        LinCIR~\cite{gu2024lincir}       & CC3M & 12.04 & 15.78 & 2.23 & 5.55  & 14.63 & 47.55 & 19.57 & 42.76 & 20.00 \\
        SPRC~\cite{bai2024sprc}         & CIRR & 25.49 & 28.54 & 15.23 & 22.47 & \underline{33.35} & \underline{52.55} & 24.20 & 37.31 & 29.89 \\
        \midrule
        \multicolumn{11}{c}{\textit{Evaluation: modification text + verbalized conditions}} \\
        \midrule
        \multirow{2}{*}{SPRC~\cite{bai2024sprc}} & CIRR
            & \underline{33.06} & \underline{35.61} & 23.76 & 31.32 & \textbf{33.96} & 44.16 & \textbf{28.21} & 37.28 & 33.42 \\
            & CondCIR$_{\mathrm{T}}$
            & 29.27 & 34.34 & \underline{25.54} & \underline{54.54} & 29.81 & 49.13 & \underline{25.83} & 42.28 & \underline{36.34} \\
        \arrayrulecolor{gray!60}\cmidrule{1-11}\arrayrulecolor{black}
        \multirow{2}{*}{QuRe~\cite{kwak2025qure}} & CIRR
            & 26.12 & 29.09 & 24.68 & 40.32 & 32.48 & 46.71 & 21.92 & 33.60 & 31.87 \\
            & CondCIR$_{\mathrm{T}}$
            & 23.99 & 33.19 & 14.86 & 43.56 & 16.73 & 50.37 & 11.82 & 36.52 & 28.88 \\
        \arrayrulecolor{gray!60}\cmidrule{1-11}\arrayrulecolor{black}
        \multirow{2}{*}{TME~\cite{li2025tme}} & CIRR
            & 25.85 & 29.06 & 17.18 & 26.35 & 28.93 & 41.37 & 22.55 & 33.68 & 28.12 \\
            & CondCIR$_{\mathrm{T}}$
            & 30.09 & 34.55 & 21.92 & 38.59 & 31.50 & 48.91 & 24.33 & 40.55 & 33.81 \\
        \midrule
        \multicolumn{11}{c}{\textit{Evaluation: modification text + explicit conditions}} \\
        \midrule
        \textbf{CtrlCIR (Ours)} & CondCIR
            & \textbf{34.69} & \textbf{48.42} & \textbf{29.25} & \textbf{68.91} & 31.41 & \textbf{74.95} & 22.68 & \underline{55.27} & \textbf{45.70} \\
        \bottomrule
    \end{tabular}%
    }
\end{table}

\begin{table}[t]
    \centering
    \scriptsize
    \setlength{\tabcolsep}{3pt}
    \renewcommand{\arraystretch}{1.1}
    \caption{Results on GeneCIS (Recall@1, \%). Best and second-best are in \textbf{bold} and \underline{underlined}.}
    \label{tab:genecis_results}
    \resizebox{\columnwidth}{!}{%
    \begin{tabular}{@{}llccccc@{}}
        \toprule
        Method & Train dataset
        & \shortstack{Focus\\Attribute} & \shortstack{Change\\Attribute}
        & \shortstack{Focus\\Object} & \shortstack{Change\\Object} & Avg \\
        \midrule
        \multicolumn{7}{c}{\textit{Evaluation: only modification text}} \\
        \midrule
        Pic2Word~\cite{saito2023pic2word}      & CC3M             & 15.65 & 13.87 & 8.42  & 6.68  & 11.16 \\
        SEARLE~\cite{baldrati2023searle}       & ImageNet1K       & 17.00 & 16.38 & 7.76  & 7.91  & 12.26 \\
        LinCIR~\cite{gu2024lincir}             & CC3M             & 16.90 & 16.19 & 8.27  & 7.40  & 12.19 \\
        PrediCIR~\cite{tang2025predicir}       & CC3M               & 18.20 & \underline{18.70} & 12.70 & 16.90 & 16.63 \\
        DiffComp~\cite{zhang2026diffcomp}      & CC3M               & \textbf{21.55} & 16.44 & 14.34 & 15.45 & 16.95 \\
        DistillCIR~\cite{zhong2025distillcir}  & CC3M             & 20.65 & 16.06 & 13.28 & 17.34 & 16.83 \\
        MagicLens-L~\cite{zhang2024magiclens}  & MagicLens        & 16.10 & 15.60 & 16.30 & 17.10 & 16.28 \\
        CompoDiff~\cite{gu2024compodiff}       & SynthTriplets18M & 13.50 & \textbf{19.20} & 8.11  & 18.71 & 14.88 \\
        \midrule
        \multicolumn{7}{c}{\textit{Evaluation: modification text + verbalized conditions}} \\
        \midrule
        \multirow{2}{*}{SPRC~\cite{bai2024sprc}} & CIRR
            & 17.95 & 14.82 & 16.38 & 14.95 & 16.03 \\
            & CondCIR$_{\mathrm{T}}$
            & 18.15 & 14.54 & 18.47 & 19.44 & 17.65 \\
        \arrayrulecolor{gray!60}\cmidrule{1-7}\arrayrulecolor{black}
        \multirow{2}{*}{QuRe~\cite{kwak2025qure}} & CIRR
            & 19.65 & 17.85 & \textbf{20.00} & 17.12 & 18.65 \\
            & CondCIR$_{\mathrm{T}}$
            & 17.40 & 15.01 & 13.62 & 15.97 & 15.50 \\
        \arrayrulecolor{gray!60}\cmidrule{1-7}\arrayrulecolor{black}
        \multirow{2}{*}{TME~\cite{li2025tme}} & CIRR
            & 19.15 & 16.15 & 18.78 & 18.47 & 18.14 \\
            & CondCIR$_{\mathrm{T}}$
            & 20.35 & 15.62 & 16.02 & \textbf{22.76} & \underline{18.69} \\
        \midrule
        \multicolumn{7}{c}{\textit{Evaluation: modification text + explicit conditions}} \\
        \midrule
        \textbf{CtrlCIR (Ours)} & CondCIR
        & \underline{21.30} & 17.47 & \underline{19.44} & \underline{21.63} & \textbf{19.96} \\
        \bottomrule
    \end{tabular}%
    }
\end{table}

\begin{table}[t]
    \centering
    \scriptsize
    \setlength{\tabcolsep}{2.5pt}
    \renewcommand{\arraystretch}{1.1}
    \caption{Results on MA-CIR (\%). LR, TB, SR, S, A, C, OR, and NO denote Left/Right, Top/Bottom, Spatial Reasoning, Size, Action, Color, Object Reasoning, and Naive Object, respectively. Best and second-best are in \textbf{bold} and \underline{underlined}.}
    \label{tab:maci_results}
    \resizebox{\columnwidth}{!}{%
    \begin{tabular}{@{}llccccccccc@{}}
        \toprule
        Method & Train dataset & LR & TB & SR & S & A & C & OR & NO & Avg \\
        \midrule
        \multicolumn{11}{c}{\textit{Evaluation: only modification text}} \\
        \midrule
        Pic2Word~\cite{saito2023pic2word}    & CC3M             & 20.60 & 23.10 & 16.80 & 17.30 & 25.60 & 31.00 & 22.50 & 22.80 & 22.40 \\
        SEARLE~\cite{baldrati2023searle}      & ImageNet1K       & 22.60 & 26.30 & 19.20 & 18.50 & 27.70 & 25.20 & 18.30 & 20.50 & 22.30 \\
        LinCIR~\cite{gu2024lincir}      & CC3M             & 21.40 & 27.60 & 18.60 & 20.20 & 25.20 & 26.90 & 21.80 & 25.00 & 23.30 \\
        FTI4CIR~\cite{lin2024fti4cir}     & ImageNet1K       & 20.10 & 28.80 & 18.00 & 17.30 & 32.20 & 32.60 & \underline{23.90} & 21.60 & 24.40 \\
        Context-I2W~\cite{tang2024contexti2w} & CC3M             & 17.90 & 23.90 & 20.50 & 15.50 & 28.50 & 27.60 & 17.50 & 20.90 & 21.50 \\
        Bi-BLIP4CIR~\cite{liu2024biblip4cir} & CIRR             & 25.80 & 20.60 & 14.30 & 22.60 & 26.90 & 34.00 & 21.80 & 24.60 & 23.80 \\
        CompoDiff~\cite{gu2024compodiff}   & SynthTriplets18M & 19.40 & 21.00 & 24.20 & 21.40 & 24.00 & 27.90 & 22.50 & 23.00 & 23.00 \\
        MagicLens-L~\cite{zhang2024magiclens}   & MagicLens        & \textbf{35.70} & 34.60 & \underline{30.40} & 28.00 & 31.00 & 38.40 & 14.00 & 19.80 & 29.00 \\
        SPRC~\cite{bai2024sprc}        & CIRR             & 28.20 & 29.60 & 25.50 & \underline{32.70} & 31.00 & 31.60 & 15.80 & 22.40 & 27.10 \\
        \midrule
        \multicolumn{11}{c}{\textit{Evaluation: modification text + verbalized conditions}} \\
        \midrule
        \multirow{2}{*}{SPRC~\cite{bai2024sprc}} & CIRR
            & 26.59 & 27.57 & 26.09 & 31.55 & 31.82 & 29.59 & 15.79 & 20.90 & 26.24 \\
            & CondCIR$_{\mathrm{T}}$
            & 28.17 & 30.45 & 26.09 & 23.81 & 34.30 & 34.01 & 15.79 & 29.10 & 27.72 \\
        \arrayrulecolor{gray!60}\cmidrule{1-11}\arrayrulecolor{black}
        \multirow{2}{*}{QuRe~\cite{kwak2025qure}} & CIRR
            & 30.56 & 23.46 & 23.60 & 26.79 & 30.17 & 31.97 & 18.95 & 26.49 & 26.50 \\
            & CondCIR$_{\mathrm{T}}$
            & \underline{34.13} & \underline{35.39} & 26.09 & 30.95 & \underline{37.60} & \textbf{39.80} & \textbf{24.56} & \underline{31.34} & \underline{32.48} \\
        \arrayrulecolor{gray!60}\cmidrule{1-11}\arrayrulecolor{black}
        \multirow{2}{*}{TME~\cite{li2025tme}} & CIRR
            & 22.22 & 22.22 & 28.57 & 24.40 & 34.30 & 25.51 & 17.19 & 20.15 & 24.32 \\
            & CondCIR$_{\mathrm{T}}$
            & 23.81 & 33.74 & 27.95 & 29.17 & 36.78 & \underline{38.44} & 16.49 & 28.36 & 29.34 \\
        \midrule
        \multicolumn{11}{c}{\textit{Evaluation: modification text + explicit conditions}} \\
        \midrule
        \textbf{CtrlCIR (Ours)} & CondCIR
            & \underline{34.13} & \textbf{38.27} & \textbf{35.40} & \textbf{40.48} & \textbf{40.91} & 36.39 & \textbf{24.56} & \textbf{33.21} & \textbf{35.42} \\
        \bottomrule
    \end{tabular}%
    }
\end{table}

\subsubsection{Evaluation on CondCIR}

Table~\ref{tab:main_results} reports mAP@$K$ over the evaluation gallery and mAP$_s$@$K$ within the query's subset, defined as the images generated from the query's own reference. CtrlCIR outperforms all baselines on every metric, including those trained on CondCIR$_{\mathrm{T}}$ with the same conditions verbalized. The gap is particularly notable on mAP$_s$, where a retrieved image must satisfy both the modification text and every condition to be correct, indicating that CtrlCIR is especially effective at integrating the two so that it reflects all requirements even among images derived from the same reference. Since the baselines receive the same condition information, this gap suggests that the benefit comes from how the conditions are given, as explicit condition tokens steer the extracted image features more directly than a sentence mixed into the modification text.

\subsubsection{Evaluation on Other Benchmarks}

\noindent\textbf{OACIRR.} As shown in Table~\ref{tab:oacirr_results}, CtrlCIR achieves the best average. OACIRR reports R@1 and Rid@1: R@1 counts a retrieval as correct if it matches the annotated target, whereas Rid@1 counts it as correct if the retrieved image shows the exact same instance as the reference object. The performance gap is particularly notable on R$_{id}$@1, indicating that CtrlCIR is especially effective at retrieving the same instance rather than a merely similar one.

\noindent\textbf{GeneCIS.} Table~\ref{tab:genecis_results} shows that CtrlCIR achieves the best average, ahead of both the baselines given verbalized conditions and the methods trained on other large-scale data, while remaining competitive in every category. This indicates that explicit conditions are effective at specifying which element to focus on or change.

\noindent\textbf{MA-CIR.} As Table~\ref{tab:maci_results} reports, CtrlCIR achieves the best average, ahead of both the baselines given verbalized conditions and the many other methods trained on different data. Across the eight categories of modification text, each serving a different purpose, the best average indicates that CtrlCIR reflects the condition information and the modification text appropriately at the same time.

\noindent\textbf{CIRR and FashionIQ.} Table~\ref{tab:cirr_fiq_results} shows that CtrlCIR achieves the best R@1, R@5, and R@10 on CIRR and the best Avg@50 on FashionIQ, while remaining close to the best on the other metrics. It also outperforms the models given verbalized conditions, even though the CIRR test conditions are derived without the target image. These results indicate that explicit conditions remain effective even on general benchmarks without distinctive characteristics, by resolving the elements that the text leaves unmentioned.

\begin{table}[t]
    \centering
    \scriptsize
    \setlength{\tabcolsep}{2.5pt}
    \renewcommand{\arraystretch}{1.1}
    \caption{Results on CIRR and FashionIQ (\%). R$_s$@1 is subset recall. Best and second-best are in \textbf{bold} and \underline{underlined}.}
    \label{tab:cirr_fiq_results}
    \resizebox{\columnwidth}{!}{%
    \begin{tabular}{@{}llcccccc@{}}
        \toprule
        & & \multicolumn{4}{c}{CIRR} & \multicolumn{2}{c}{FashionIQ} \\
        \cmidrule(lr){3-6} \cmidrule(lr){7-8}
        Method & Train dataset & R@1 & R@5 & R@10 & R$_s$@1 & Avg@10 & Avg@50 \\
        \midrule
        \multicolumn{8}{c}{\textit{Evaluation: only modification text}} \\
        \midrule
        Pic2Word~\cite{saito2023pic2word}    & CC3M             & 23.90 & 51.70 & 65.30 & 53.76 & 24.70 & 43.70 \\
        SEARLE-XL~\cite{baldrati2023searle}   & ImageNet1K       & 24.24 & 52.48 & 66.29 & 53.76 & 25.56 & 46.23 \\
        LinCIR~\cite{gu2024lincir}      & CC3M             & 25.04 & 53.25 & 66.68 & 57.11 & 26.28 & 46.49 \\
        DistillCIR~\cite{zhong2025distillcir}  & CC3M             & 32.34 & 63.58 & 74.29 & 66.75 & 30.04 & 50.17 \\
        PrediCIR~\cite{tang2025predicir}    & CC3M               & 27.20 & 57.00 & 70.20 & --    & 30.10 & 52.30 \\
        HIT~\cite{li2025hit}         & CC3M               & 27.90 & 57.60 & 70.50 & --    & 30.30 & 51.00 \\
        DiffComp~\cite{zhang2026diffcomp}    & CC3M               & 32.36 & 62.90 & {74.88} & 64.92 & 32.62 & 53.85 \\
        CompoDiff~\cite{gu2024compodiff}   & SynthTriplets18M & 18.24 & 53.14 & --    & 57.42 & \textbf{36.02} & 48.64 \\
        MagicLens-L~\cite{zhang2024magiclens} & MagicLens        & 30.10 & 61.70 & {74.40} & 68.10 & 30.70 & 52.50 \\
        CoLLM~\cite{huynh2025collm}       & MTCIR               & \underline{34.70} & -- & 77.00 & -- & 32.90 & \underline{54.20} \\
        \midrule
        \multicolumn{8}{c}{\textit{Evaluation: modification text + verbalized conditions}} \\
        \midrule
        SPRC~\cite{bai2024sprc} & CondCIR$_{\mathrm{T}}$ & 32.33 & 66.08 & 76.67 & 67.27 & 29.55 & 50.57 \\
        QuRe~\cite{kwak2025qure} & CondCIR$_{\mathrm{T}}$ & 20.88 & 43.31 & 58.34 & 49.70 & 28.68 & 47.86 \\
        TME~\cite{li2025tme}  & CondCIR$_{\mathrm{T}}$ & 33.69 & \underline{67.19} & \underline{77.13} & \textbf{68.94} & 29.18 & 50.61 \\
        \midrule
        \multicolumn{8}{c}{\textit{Evaluation: modification text + explicit conditions}} \\
        \midrule
        \textbf{CtrlCIR (Ours)} & CondCIR
        & \textbf{35.97} & \textbf{68.43} & \textbf{79.53} & \underline{68.57} & \underline{33.49} & \textbf{54.52} \\
        \bottomrule
    \end{tabular}%
    }
\end{table}


\begin{figure*}[t]
    \centering
    \includegraphics[width=\textwidth]{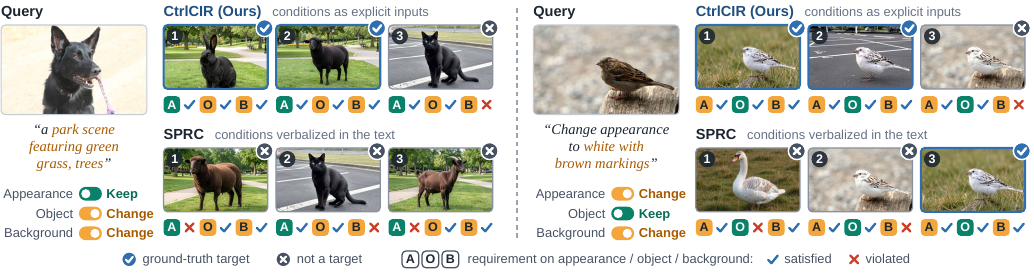}
    \caption{Qualitative comparison between CtrlCIR and SPRC~\cite{bai2024sprc}. The left shows the reference image, modification text, and conditions, and the right shows the top-3 results of each model. SPRC is trained and evaluated on CondCIR$_{\mathrm{T}}$, where the conditions are verbalized in the text, whereas CtrlCIR takes them as explicit inputs.}
    \label{fig:qualitative}
\end{figure*}

\subsection{Ablation Study}
\label{sec:ablation}

\noindent\textbf{Impact of condition modeling.} Table~\ref{tab:explicit_vs_verbalized} shows that conditions are essential for retrieval and that how they are modeled matters. Without any condition, performance drops sharply, since the intended requirements cannot be resolved from the text alone. Verbalizing the conditions in the modification text recovers a large part of this gap, and giving them as explicit inputs improves retrieval further, indicating that CtrlCIR is especially effective when the conditions are entered separately from the text, as the condition tokens directly steer which image features are extracted. This benefit holds with a single positive as well, where explicit conditions still outperform the verbalized variant trained with all positives, and multi-target supervision adds a further gain. Additional ablation studies are in the supplementary material.

\begin{table}[t]
    \centering
    \scriptsize
    \setlength{\tabcolsep}{3pt}
    \renewcommand{\arraystretch}{1.1}
    \caption{Ablation on the condition input, TCE+CQM, and multi-target supervision on the CondCIR evaluation set (\%). Verbalized: conditions appended to the text as CondCIR$_{\mathrm{T}}$ sentences. Explicit: conditions given as separate inputs. TCE+CQM: our condition encoder and query modulator. Multi-target: training with all annotated positives instead of a single positive. Best results are in \textbf{bold}.}
    \label{tab:explicit_vs_verbalized}
    \resizebox{\columnwidth}{!}{%
    \begin{tabular}{@{}ccccccc@{}}
        \toprule
        \multicolumn{2}{c}{Condition input} & & & \multicolumn{3}{c}{mAP@$K$} \\
        \cmidrule(lr){1-2} \cmidrule(lr){5-7}
        Verbalized & Explicit & TCE+CQM & Multi-target & 5 & 10 & 25 \\
        \midrule
        \xmark & \xmark & \xmark & \cmark & 60.66 & 63.03 & 63.41 \\
        \cmark & \xmark & \xmark & \cmark & 75.05 & 76.12 & 76.52 \\
        \cmark & \xmark & \cmark & \cmark & 75.13 & 76.21 & 76.60 \\
        \xmark & \cmark & \cmark & \xmark & 77.43 & 78.36 & 78.70 \\
        \midrule
        \xmark & \cmark & \cmark & \cmark & \textbf{79.02} & \textbf{79.97} & \textbf{80.23} \\
        \bottomrule
    \end{tabular}%
    }
\end{table}

\begin{figure}[t]
    \centering
    \includegraphics[width=\columnwidth]{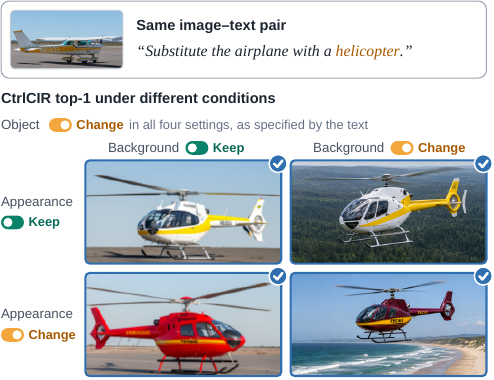}
    \caption{Top-1 results of CtrlCIR for the same reference image and modification text under different conditions.}
    \label{fig:fig5}
\end{figure}


\subsection{Qualitative Analysis}
\label{sec:qualitative_analysis}

Figure~\ref{fig:qualitative} compares CtrlCIR with SPRC~\cite{bai2024sprc}, which receives the conditions verbalized in the text. Both follow the modification text, but SPRC often modifies an element that should be preserved or preserves one that should be modified, whereas CtrlCIR satisfies the text and the conditions together and ranks the ground-truth targets higher. Figure~\ref{fig:fig5} further shows that, as the conditions vary for the same query, CtrlCIR retrieves targets that change only in the elements specified by the conditions while still satisfying the modification text, indicating that a single model resolves one query into different user intents.

\section{Conclusion}
\label{sec:conclusion}

We introduced condition-controlled CIR, a formulation that makes users' preservation and modification requirements explicit during both learning and retrieval. We constructed CondCIR to provide condition-dependent supervision and proposed CtrlCIR, which incorporates these requirements as dedicated inputs alongside the reference image and modification text. CtrlCIR achieves strong retrieval performance on CondCIR and generalizes across various CIR benchmarks. Its gains over baselines trained and evaluated with the same conditions expressed in text highlight the benefits of explicit condition modeling beyond providing additional information. Extending this formulation to finer-grained visual properties and free-form conditions is a natural next step toward more expressive control over visual search.

\section*{LLM Usage Statement}
Large language models and generative models were used in two ways in this work. First, as part of our method, Qwen3-VL-30B-A3B-Instruct serves as the Planner, Captioner, and Verifier in the construction of CondCIR and as the condition generator for the existing benchmarks, and FLUX.2-klein-9B generates and edits the target images, as described in Sections~\ref{sec:condcir} and~\ref{sec:quantitative_evaluation}. Second, OpenAI ChatGPT was used as research assistant throughout this work, supporting the experimental design and result analysis, drafting and revising text, and providing reviewer-style feedback on the manuscript.

{
    \small
    \bibliographystyle{ieeenat_fullname}
    \bibliography{main}
}


\end{document}


\maketitle
\raggedbottom



\appendix
\renewcommand{\thetable}{S\arabic{table}}
\renewcommand{\thefigure}{S\arabic{figure}}
\renewcommand{\theequation}{S\arabic{equation}}

This supplementary material provides visualization and analysis of the CondCIR benchmark in Section~\ref{sec:supp_dataset}, additional ablation studies in Section~\ref{sec:supp_ablation}, network details of the TCE and CQM in Section~\ref{sec:supp_network}, additional qualitative results in Section~\ref{sec:supp_qualitative}, condition derivation details for existing benchmarks in Section~\ref{sec:supp_cond}, and the construction prompts in Section~\ref{sec:supp_prompts}.

\begin{figure*}[t]
    \centering
    \includegraphics[width=\textwidth,trim=0cm 15cm 0cm 0cm, clip]{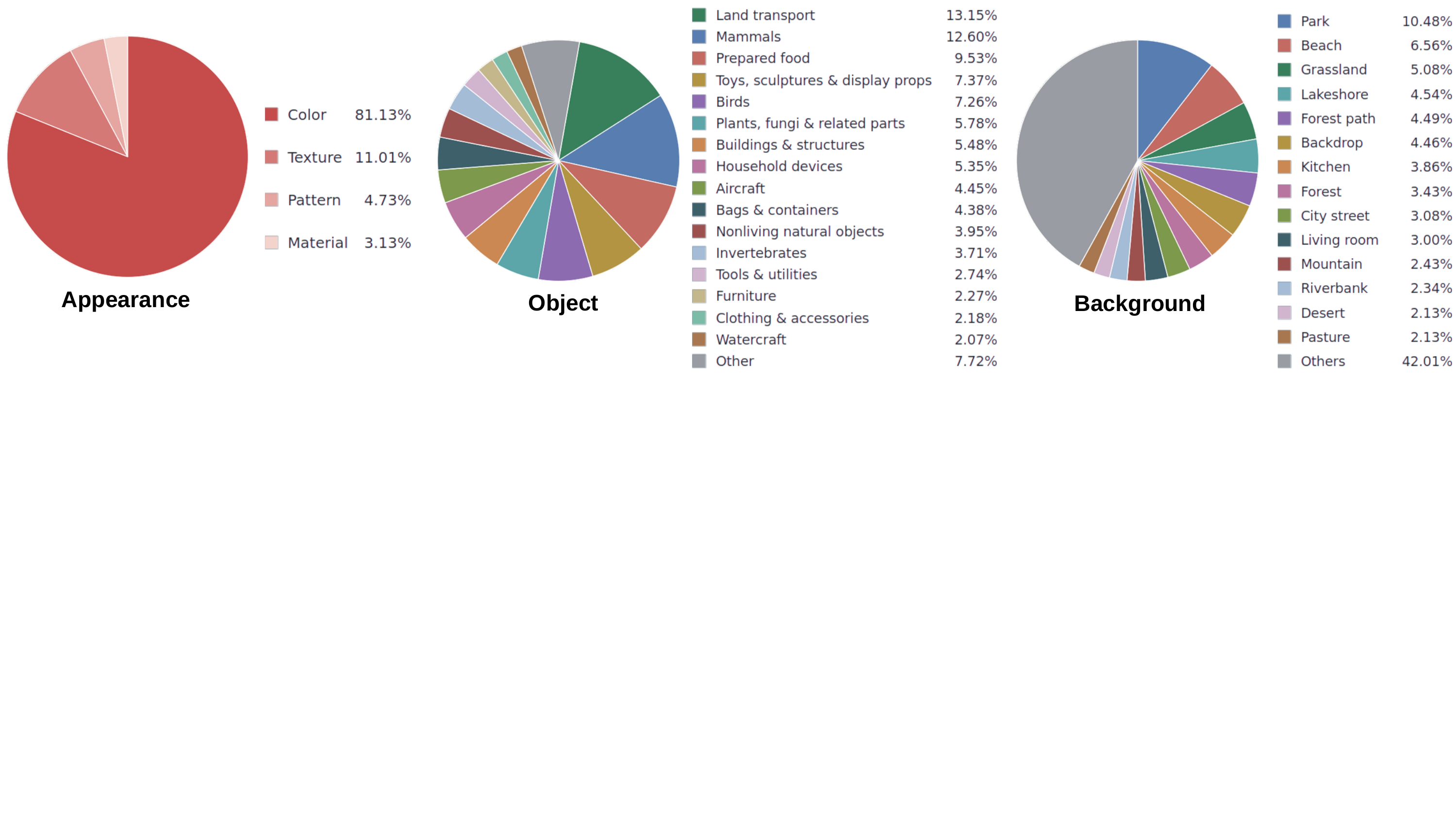}
    \caption{Distribution of appearance attributes, object categories, and background types in CondCIR.}
    \label{fig:supp_dataset}
\end{figure*}

\begin{figure*}[t]
    \centering
    \includegraphics[width=0.75\textwidth]{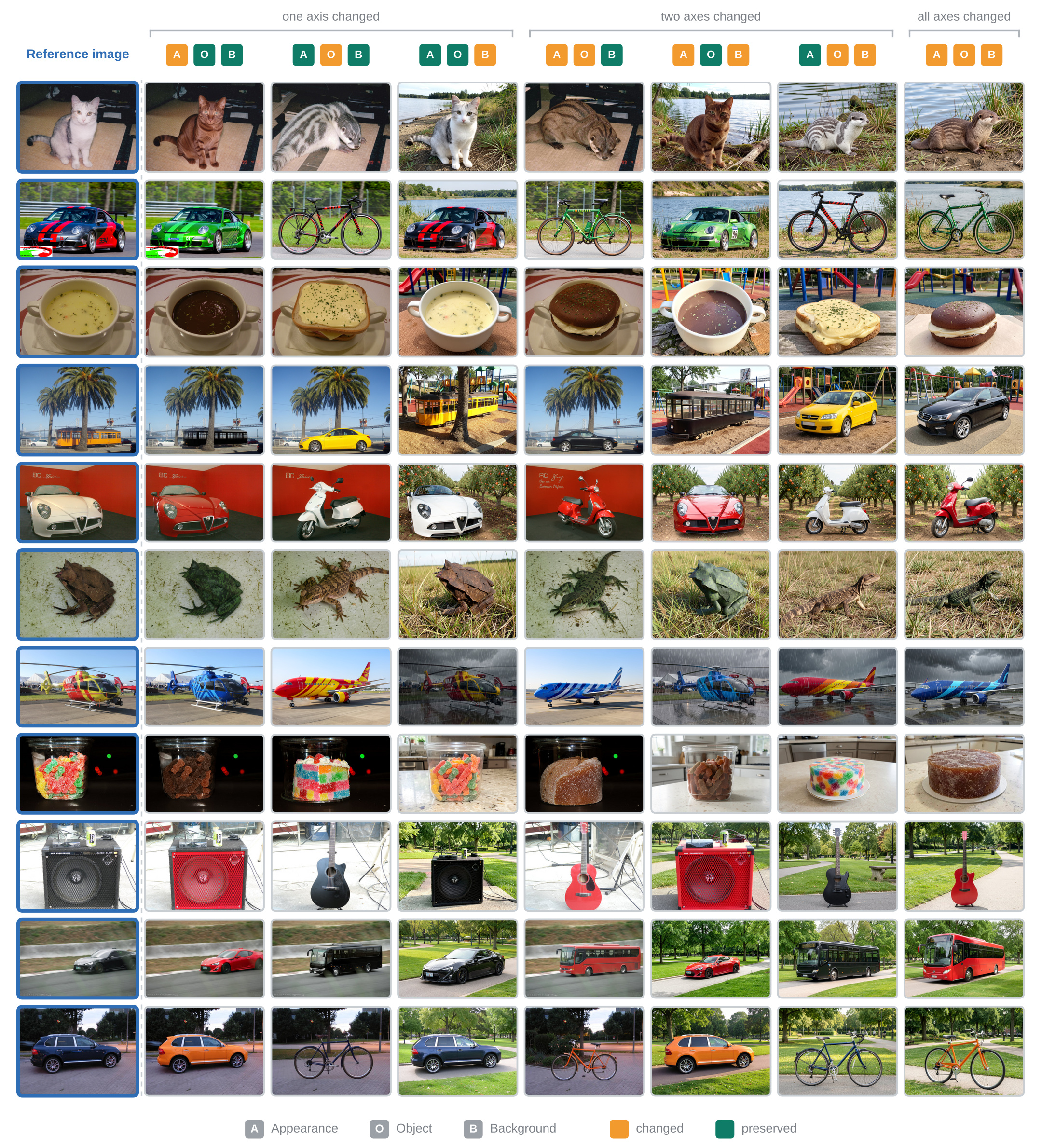}
    \caption{Variants generated from each reference image in CondCIR. Each row shows a reference image on the left and its seven variants, one for each condition combination over appearance (A), object (O), and background (B). Orange chips mark modified axes (C) and teal chips mark preserved axes (K).}
    \label{fig:supp_variant_sets}
\end{figure*}

\begin{figure*}[t]
    \centering
    \includegraphics[width=\textwidth]{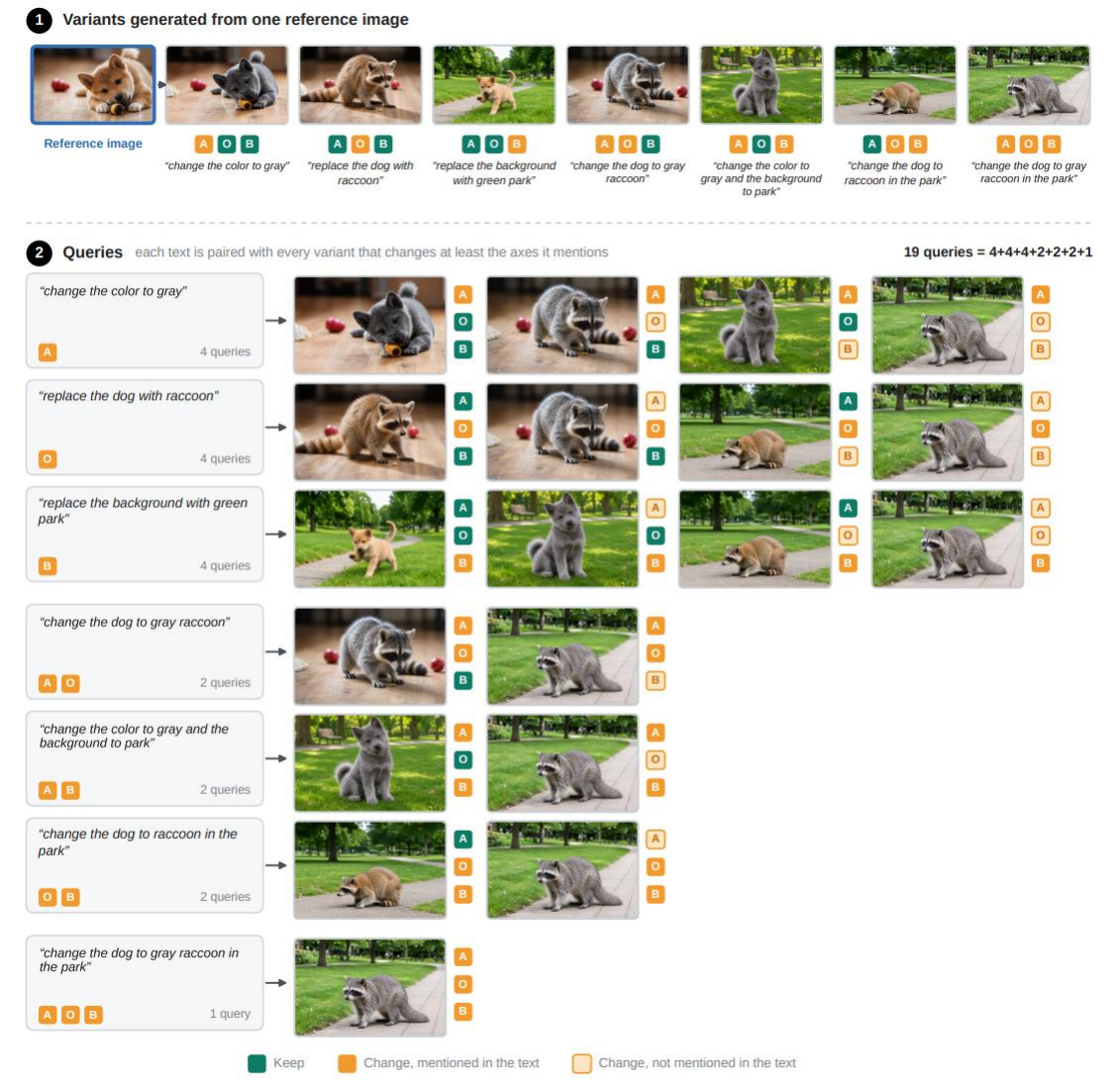}
    \caption{Query construction from a single reference image in CondCIR. (1) Seven variants are generated, one for each condition combination, and the Captioner writes a text that mentions only the axes modified in each variant. (2) Each text is paired with its own variant and every variant that modifies at least the axes it mentions, and each pairing forms a query. Axes mentioned in the text are specified changes, and the other modified axes are unspecified changes.}
    \label{fig:supp_query_generation}
\end{figure*}

\begin{figure*}[p]
    \centering
    \includegraphics[width=\textwidth,trim=0cm 4cm 0cm 0cm, clip]{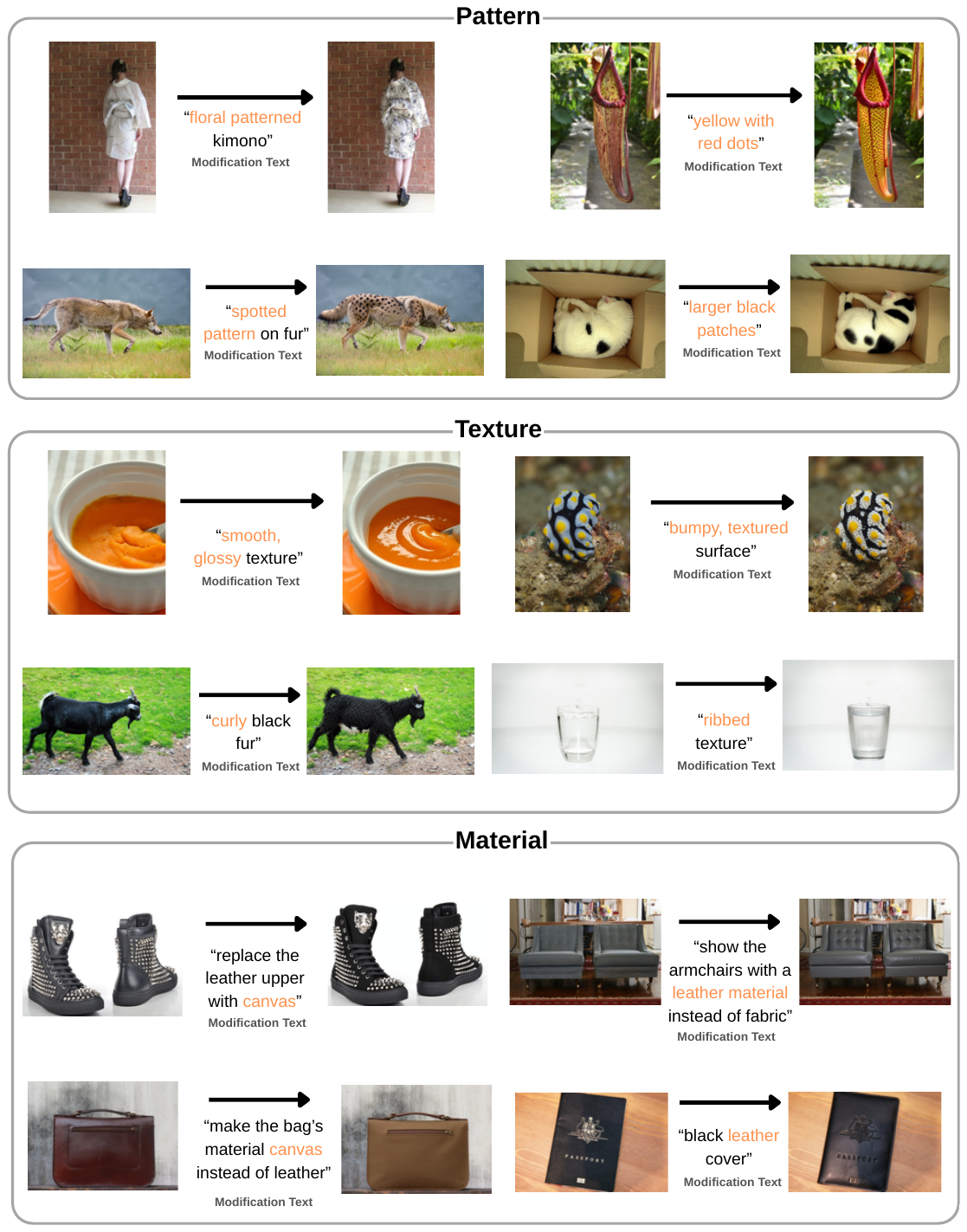}
    \caption{Examples of appearance changes in CondCIR beyond color (pattern, texture, and material). Each example shows a reference image, the modification text, and the target image.}
    \label{fig:supp_appearance}
\end{figure*}

\section{Visualization and Analysis of the CondCIR Benchmark}
\label{sec:supp_dataset}

This section analyzes the diversity of the generated images, visualizes how a reference image leads to variants and queries, and shows the appearance attributes beyond color and the sentences of CondCIR$_{\mathrm{T}}$.

\subsection{Distribution of Visual Elements}
CondCIR is built on reference images from the validation split of Open Images Dataset V7~\cite{kuznetsova2020openimages}, and Figure~\ref{fig:supp_dataset} shows the distribution of appearance attributes, object categories, and background types of the images generated from them. For appearance, color accounts for 81.13\% of the attributes, followed by texture (11.01\%), pattern (4.73\%), and material (3.13\%). Objects cover 16 named categories in addition to an Other group (7.72\%), with land transport (13.15\%), mammals (12.60\%), and prepared food (9.53\%) the most frequent. Backgrounds follow a long-tail distribution over specific scene types, such as park (10.48\%), beach (6.56\%), grassland (5.08\%), kitchen (3.86\%), and living room (3.00\%). The Others group (42.01\%) mostly consists of targets whose background condition is Keep (K) and whose reference background is not a specific scene, so the target retains it, and the remaining backgrounds are spread over many different scenes. This diversity keeps a condition from being tied to a specific color, object, or scene, so the model has to learn Keep and Change as general requirements.

\subsection{Visualization of Query Construction}
\label{sec:supp_variants}
To illustrate how CondCIR is built from a single reference image, Figure~\ref{fig:supp_variant_sets} shows the variants generated for several references before the conditions are attached. For each reference, the diffusion model generates one variant for each of the seven condition combinations with at least one axis set to Change: the three single-axis edits, the three two-axis edits, and the edit of all three axes. The Captioner then writes a text for each variant that mentions only the axes the variant changes.

Figure~\ref{fig:supp_query_generation} shows how the queries are derived from these variants. Each text is paired with its own variant and with every variant that changes at least the axes the text mentions. The axes that a text mentions are set to Change (C) as specified changes, and each remaining axis is Keep or Change depending on the paired variant, where a Change axis that the text does not mention is an unspecified change. A text that mentions a single axis is paired with four variants, a text that mentions two axes with two variants, and the text that mentions all three axes with one variant, so a reference yields up to 19 queries before filtering. The same text therefore corresponds to different targets depending on the conditions.

A query with unspecified changes is further expanded into a multi-target query. For each unspecified change, $r=3$ edited images are generated by editing only that axis of the target, so the targets of such a query share the modification in the text and the conditions but differ in how the unspecified axes are changed, whereas a query without unspecified changes has a single target. These edited images are not shown in the figures.

\subsection{Appearance Attributes}
Although color dominates, the appearance axis also covers pattern, texture, and material, and Figure~\ref{fig:supp_appearance} shows examples of each. Pattern edits add or change surface markings, texture edits change how a surface looks or feels, and material edits change what the object is made of. In all cases the focal object keeps its position and remains the same object, and only its surface changes. For this reason, appearance is defined as the surface attributes of the focal object, independent of the object itself as described in Section 3.1 of the main paper, and both the Planner and the Verifier, which are described in Section~\ref{sec:supp_prompts}, judge appearance with the same attribute definitions, separately from object identity.

\subsection{Condition Sentences of \texorpdfstring{CondCIR$_{\mathrm{T}}$}{CondCIR-T}}
\label{sec:supp_condt}
CondCIR$_{\mathrm{T}}$ converts the condition on each axis into a fixed sentence and appends it to the modification text, as described in Section 3.4 of the main paper. For an axis marked K, the sentences are ``Preserve the original appearance attribute.'', ``Preserve the same object.'', and ``Preserve the same background.'' for appearance, object, and background, respectively. For an axis marked C, the sentences are ``Change the appearance attribute.'', ``Change the object to a different one.'', and ``Change the background.'' The three sentences, one for each axis, are appended to the modification text in the order of appearance, object, and background. The same sentences verbalize the derived conditions of existing benchmarks for the baselines, as described in Section~\ref{sec:supp_cond}.

\section{Additional Ablation Studies}
\label{sec:supp_ablation}

This section evaluates the conditions derived without the target image, ablates the components of CtrlCIR, and measures the inference cost. Unless otherwise noted, all experiments are conducted on the CondCIR evaluation set.

\begin{table}[t]
    \centering
    \scriptsize
    \setlength{\tabcolsep}{3pt}
    \renewcommand{\arraystretch}{1.1}
    \caption{Results on OACIRR, GeneCIS, and MA-CIR (\%). For each benchmark, we report the average over its domains, tasks, or categories. Conditions are derived without the target image. -- indicates that the method is not evaluated on the benchmark. Best and second-best are in \textbf{bold} and \underline{underlined}.}
    \label{tab:merged_results}
    \resizebox{\columnwidth}{!}{%
    \begin{tabular}{@{}llccc@{}}
        \toprule
        Method & Train dataset & OACIRR & GeneCIS & MA-CIR \\
        \midrule
        \multicolumn{5}{c}{\textit{Evaluation: only modification text}} \\
        \midrule
        Pic2Word~\cite{saito2023pic2word}       & CC3M             & 22.36 & 11.16 & 22.40 \\
        SEARLE~\cite{baldrati2023searle}        & ImageNet1K       & --    & 12.26 & 22.30 \\
        LinCIR~\cite{gu2024lincir}              & CC3M             & 20.00 & 12.19 & 23.30 \\
        FTI4CIR~\cite{lin2024fti4cir}           & ImageNet1K       & --    & --    & 24.40 \\
        Context-I2W~\cite{tang2024contexti2w}   & CC3M             & --    & --    & 21.50 \\
        PrediCIR~\cite{tang2025predicir}        & CC3M             & --    & 16.63 & --    \\
        DiffComp~\cite{zhang2026diffcomp}       & CC3M             & --    & 16.95 & --    \\
        DistillCIR~\cite{zhong2025distillcir}   & CC3M             & --    & 16.83 & --    \\
        Bi-BLIP4CIR~\cite{liu2024biblip4cir}    & CIRR             & --    & --    & 23.80 \\
        CompoDiff~\cite{gu2024compodiff}        & SynthTriplets18M & --    & 14.88 & 23.00 \\
        MagicLens-L~\cite{zhang2024magiclens}   & MagicLens        & --    & 16.28 & 29.00 \\
        SPRC~\cite{bai2024sprc}                 & CIRR             & 29.89 & --    & 27.10 \\
        \midrule
        \multicolumn{5}{c}{\textit{Evaluation: modification text + verbalized conditions (w/o target)}} \\
        \midrule
        \multirow{2}{*}{SPRC~\cite{bai2024sprc}} & CIRR
            & 29.52 & 15.78 & 25.02 \\
            & CondCIR$_{\mathrm{T}}$
            & 30.61 & 16.39 & 26.86 \\
        \arrayrulecolor{gray!60}\cmidrule{1-5}\arrayrulecolor{black}
        \multirow{2}{*}{QuRe~\cite{kwak2025qure}} & CIRR
            & 30.47 & \underline{18.05} & 25.61 \\
            & CondCIR$_{\mathrm{T}}$
            & 28.23 & 14.82 & \underline{30.83} \\
        \arrayrulecolor{gray!60}\cmidrule{1-5}\arrayrulecolor{black}
        \multirow{2}{*}{TME~\cite{li2025tme}} & CIRR
            & 26.73 & 17.77 & 23.34 \\
            & CondCIR$_{\mathrm{T}}$
            & \underline{32.01} & 18.03 & 28.53 \\
        \midrule
        \multicolumn{5}{c}{\textit{Evaluation: modification text + explicit conditions (w/o target)}} \\
        \midrule
        \textbf{CtrlCIR (Ours)} & CondCIR
            & \textbf{43.45} &  \textbf{19.31} &  \textbf{34.19} \\
        \bottomrule
    \end{tabular}%
    }
\end{table}

\subsection{Evaluation without the Target Image}
\label{sec:supp_notarget}
In the main paper, the conditions of existing benchmarks are derived with the target image of each triplet, which is not available when a user issues a query. To examine whether the benefit of explicit conditions depends on this information, Table~\ref{tab:merged_results} evaluates OACIRR~\cite{yang2026referential}, GeneCIS~\cite{vaze2023genecis}, and MA-CIR~\cite{byun2025macir} with conditions derived by the VLM~\cite{bai2025qwen3vl} without the target image. The VLM receives only the reference image and the modification text, assigns C to the axes that the text requests or necessarily implies to modify, and fixes the axes it cannot determine to K. SPRC~\cite{bai2024sprc}, QuRe~\cite{kwak2025qure}, and TME~\cite{li2025tme} receive these conditions verbalized in the format of CondCIR$_{\mathrm{T}}$, as described in Section~\ref{sec:supp_condt}, whereas CtrlCIR takes them as explicit inputs.

Table~\ref{tab:merged_results} shows that CtrlCIR achieves the best average on all three benchmarks, ahead of both the baselines given the same verbalized conditions and the methods that use the modification text only. These results indicate that the benefit of explicit conditions does not rely on information from the target image. Here, the conditions are inferred from the reference image and the modification text alone, as they would be when a user issues a query, so CtrlCIR is evaluated with the same information that is available in practice. The advantage holds on OACIRR, where the instance of the reference must be preserved, on GeneCIS, where an attribute or object is the focus, and on MA-CIR, where the modification texts are diverse. Explicit conditions are therefore effective across benchmarks with different characteristics, even when they are derived without the target image.

\begin{table}[t]
    \centering
    \footnotesize
    \setlength{\tabcolsep}{6pt}
    \renewcommand{\arraystretch}{1.1}
    \caption{Ablation on the input modalities of CtrlCIR on the CondCIR evaluation set (\%). Each setting is trained and evaluated with only the indicated inputs. Best and second-best are in \textbf{bold} and \underline{underlined}.}
    \label{tab:ablation_input}
    \begin{tabular}{@{}lcccrr@{}}
        \toprule
        Setting & Image & Text & Condition & mAP@5 & mAP@10 \\
        \midrule
        \multirow{3}{*}{Single input}
            & $\checkmark$ & $\times$     & $\times$     & 18.52 & 22.25 \\
            & $\times$     & $\checkmark$ & $\times$     & 45.69 & 47.33 \\
            & $\times$     & $\times$     & $\checkmark$ & 0.19  & 0.22  \\
        \cmidrule{1-6}
        \multirow{3}{*}{Two inputs}
            & $\checkmark$ & $\checkmark$ & $\times$     & \underline{60.91} & \underline{63.28} \\
            & $\checkmark$ & $\times$     & $\checkmark$ & 51.31 & 52.89 \\
            & $\times$     & $\checkmark$ & $\checkmark$ & 57.22 & 58.73 \\
        \cmidrule{1-6}
        All inputs
            & $\checkmark$ & $\checkmark$ & $\checkmark$ & \textbf{79.02} & \textbf{79.97} \\
        \bottomrule
    \end{tabular}
\end{table}

\subsection{Input Modalities}
To examine the role of each input of CtrlCIR, Table~\ref{tab:ablation_input} ablates the image, the text, and the conditions. Each setting is trained and evaluated with only the indicated inputs, so a model without conditions is trained without ever seeing them, rather than being a model trained with conditions and tested with them removed. The TCE and CQM are kept in every setting, and a removed input is simply not given to the model. For the text, this applies to both of its paths, the sentence embedding given to the TCE and the tokens given to the Q-Former~\cite{li2023blip2}.

The image and text together already narrow down the candidates, but they cannot tell which of the unmentioned elements should be preserved or modified. Since a given reference and text are linked to different targets depending on the conditions in CondCIR, a model without conditions must return the same ranking for all of these intents and can match only some of them. Adding the conditions to the image and text yields a large improvement, indicating that the conditions carry information that neither the image nor the text provides. The conditions alone are close to chance, since only a few condition combinations exist and they cannot identify a query by themselves, yet they are complementary to the image and text. The text is more informative than the image alone because it specifies the change, whereas the image provides the content to be preserved, and neither suffices alone.

\subsection{TCE Inputs}
Since the TCE is designed to interpret the conditions together with the text, Table~\ref{tab:ablation_tce} examines what it should receive. In the first row, the TCE and CQM are removed and the learnable query tokens are used without modulation. In the other rows, the TCE receives the modification text only, the conditions only, or both. The text is also given to the Q-Former as tokens in all settings.

Giving the text alone to the TCE brings only a marginal improvement over removing the TCE and CQM, since the text already enters the Q-Former directly and the TCE gains no new information. The conditions provide this information and account for most of the gain. Adding the text to the conditions improves the result further, indicating that the TCE is especially effective when the conditions are interpreted together with the text, since the same condition calls for different outcomes depending on the modification.

\begin{table}[t]
    \centering
    \footnotesize
    \setlength{\tabcolsep}{6pt}
    \renewcommand{\arraystretch}{1.1}
    \caption{Ablation on the TCE input of CtrlCIR on the CondCIR evaluation set (\%). Condition and Text denote whether the explicit conditions and the modification text are given to the TCE. The first row removes the TCE and CQM. Best results are in \textbf{bold}.}
    \label{tab:ablation_tce}
    \begin{tabular}{@{}ccccc@{}}
        \toprule
        Condition & Text & mAP@5 & mAP@10 & mAP@25 \\
        \midrule
        $\times$     & $\times$     & 60.66 & 63.03 & 63.41 \\
        $\times$     & $\checkmark$ & 60.91 & 63.28 & 63.66 \\
        $\checkmark$ & $\times$     & 77.56 & 78.51 & 79.09 \\
        \midrule
        $\checkmark$ & $\checkmark$ & \textbf{79.02} & \textbf{79.97} & \textbf{80.23} \\
        \bottomrule
    \end{tabular}
\end{table}

\subsection{TCE Architecture}
To examine whether a more expressive network benefits the TCE, Table~\ref{tab:ablation_tcc} replaces the MLP with a Transformer~\cite{vaswani2017attention} that applies two self-attention layers over the three condition embeddings and the sentence embedding, processed as a sequence of four tokens. The MLP performs slightly better. Since the TCE receives only four input vectors, a simple MLP over their concatenation suffices to combine the text and the conditions, and the token mixing of self-attention adds little. We therefore use the simpler MLP.

\begin{table}[t]
    \centering
    \footnotesize
    \setlength{\tabcolsep}{6pt}
    \renewcommand{\arraystretch}{1.1}
    \caption{Ablation on the network architecture of the TCE of CtrlCIR on the CondCIR evaluation set (\%). Transformer denotes a network with two self-attention layers. Best results are in \textbf{bold}.}
    \label{tab:ablation_tcc}
    \begin{tabular}{@{}lccc@{}}
        \toprule
        TCE network & mAP@5 & mAP@10 & mAP@25 \\
        \midrule
        Transformer & 78.47 & 79.37 & 79.66 \\
        \midrule
        \textbf{MLP (Ours)} & \textbf{79.02} & \textbf{79.97} & \textbf{80.23} \\
        \bottomrule
    \end{tabular}
\end{table}

\subsection{CQM Design}
To verify the design of the CQM, Table~\ref{tab:ablation_cqr} compares different ways of injecting the condition information into the $M=32$ learnable query tokens. In FiLM modulation~\cite{perez2018film}, the TCE outputs two embeddings that are used as a scale and a shift applied to all query tokens. In token concatenation, the TCE outputs three embeddings that are appended to the query tokens, so the Q-Former processes 35 tokens. Our cross-attention~\cite{vaswani2017attention} lets the query tokens attend to the condition tokens and adds the result to the queries. Cross-attention performs best on all metrics.

Token concatenation performs worst. It leaves the query tokens unchanged by the condition, so the condition can influence them only indirectly through the attention layers of the Q-Former. FiLM modifies the queries directly and performs better, but it applies the same scale and shift to every query token, so the tokens cannot read different parts of the condition. In contrast, cross-attention lets each query token choose how much to take from each condition token, while the residual form keeps the shared structure of the queries. These results indicate that cross-attention is especially effective at steering a shared set of query tokens toward the evidence to be preserved or modified.

\begin{table}[t]
    \centering
    \footnotesize
    \setlength{\tabcolsep}{6pt}
    \renewcommand{\arraystretch}{1.1}
    \caption{Ablation on how the CQM of CtrlCIR injects the condition tokens into the learnable query tokens on the CondCIR evaluation set (\%). Best and second-best are in \textbf{bold} and \underline{underlined}.}
    \label{tab:ablation_cqr}
    \begin{tabular}{@{}lccc@{}}
        \toprule
        CQM injection & mAP@5 & mAP@10 & mAP@25 \\
        \midrule
        FiLM modulation     & \underline{77.47} & \underline{78.21} & \underline{78.66} \\
        Token concatenation & 76.51 & 77.46 & 78.12 \\
        \midrule
        \textbf{Cross-attention (Ours)} & \textbf{79.02} & \textbf{79.97} & \textbf{80.23} \\
        \bottomrule
    \end{tabular}
\end{table}

\subsection{Loss Terms}
To examine the contribution of each direction of the bidirectional objective, Table~\ref{tab:ablation_loss} ablates its two terms. $\mathcal{L}_{\mathrm{QAC}}$ alone accounts for most of the performance, since it directly optimizes the ranking of targets for a given query. $\mathcal{L}_{\mathrm{TAC}}$ alone is considerably weaker, since it does not train the model to discriminate among the targets of a single query. Adding $\mathcal{L}_{\mathrm{TAC}}$ to $\mathcal{L}_{\mathrm{QAC}}$ gives the best result, as it additionally aligns each target with all of its compatible queries.

\begin{table}[t]
    \centering
    \footnotesize
    \setlength{\tabcolsep}{6pt}
    \renewcommand{\arraystretch}{1.1}
    \caption{Ablation on the loss terms of CtrlCIR on the CondCIR evaluation set (\%). Best results are in \textbf{bold}.}
    \label{tab:ablation_loss}
    \begin{tabular}{@{}lcccc@{}}
        \toprule
        Method & $\mathcal{L}_{\mathrm{QAC}}$ & $\mathcal{L}_{\mathrm{TAC}}$ & mAP@5 & mAP@10 \\
        \midrule
        -                       & $\times$     & $\checkmark$ & 69.96 & 71.14 \\
        -                       & $\checkmark$ & $\times$     & 78.07 & 79.00 \\
        \midrule
        \textbf{CtrlCIR (Ours)} & $\checkmark$ & $\checkmark$ & \textbf{79.02} & \textbf{79.97} \\
        \bottomrule
    \end{tabular}
\end{table}

\subsection{Number of Condition Tokens}
\begin{figure}[t]
    \centering
    \begin{tikzpicture}
        \begin{axis}[
            width=0.95\columnwidth,
            height=5.2cm,
            xlabel={Number of condition tokens $N_c$},
            ylabel={mAP (\%)},
            xmin=0.6, xmax=5.4,
            ymin=77.0, ymax=81.0,
            xtick={1,2,3,4,5},
            ytick={77,78,79,80,81},
            grid=major,
            grid style={dashed, gray!40},
            tick label style={font=\footnotesize},
            label style={font=\footnotesize},
            legend style={font=\scriptsize, at={(0.97,0.05)}, anchor=south east},
        ]
            \addplot[color=red!75!black, mark=square*, mark size=2pt, thick] coordinates {
                (1,77.45) (2,78.49) (3,79.02) (4,78.78) (5,78.67)
            };
            \addlegendentry{mAP@5}

            \addplot[color=blue!70!black, mark=*, mark size=2pt, thick] coordinates {
                (1,78.46) (2,79.42) (3,79.97) (4,79.67) (5,79.58)
            };
            \addlegendentry{mAP@10}

            \addplot[color=green!50!black, mark=triangle*, mark size=2.5pt, thick] coordinates {
                (1,78.74) (2,79.73) (3,80.23) (4,79.95) (5,79.88)
            };
            \addlegendentry{mAP@25}

            \draw[dashed, gray] (axis cs:3,77.0) -- (axis cs:3,81.0);
        \end{axis}
    \end{tikzpicture}
    \caption{Ablation on the number of condition tokens $N_c$ of CtrlCIR on the CondCIR evaluation set. The dashed line marks the setting used in CtrlCIR ($N_c=3$).}
    \label{fig:ablation_tcc_tokens}
\end{figure}
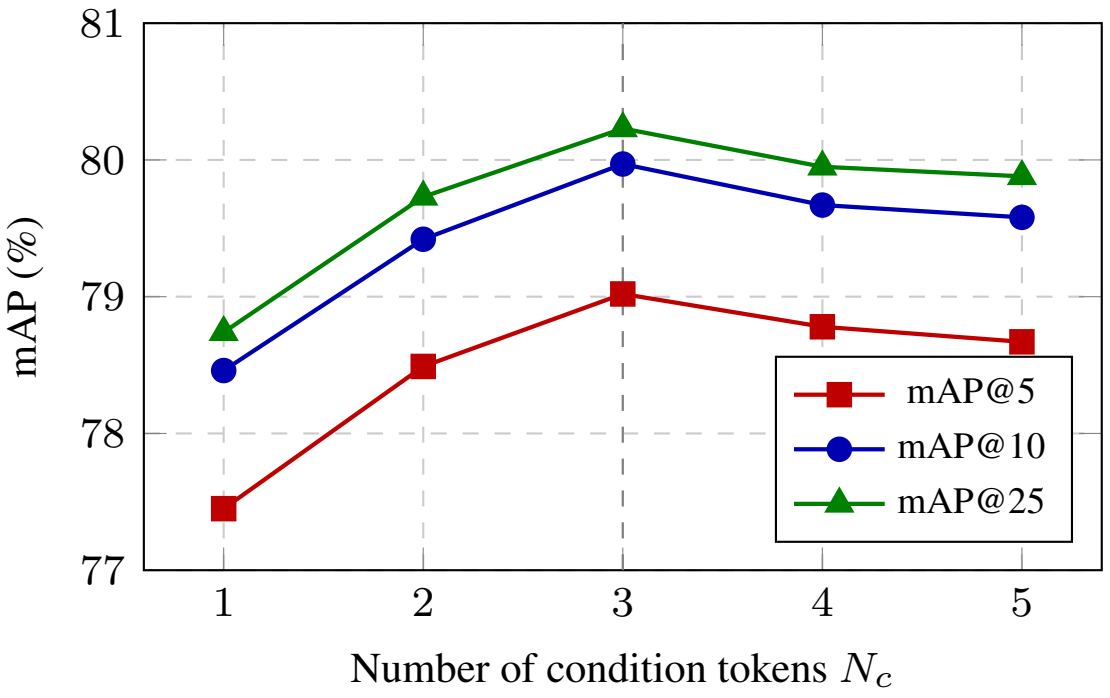

To examine the sensitivity to the capacity of the condition representation, Figure~\ref{fig:ablation_tcc_tokens} varies the number $N_c$ of condition tokens that the TCE outputs. A single token gives the lowest performance, since one vector has to carry the whole text-aware condition. Performance increases up to $N_c=3$ and then decreases slightly for $N_c=4$ and $N_c=5$, so additional tokens bring no further benefit. We use $N_c=3$ as the smallest setting that reaches the best result. Every token mixes the text and all three conditions, so $N_c$ is independent of the number of axes, and the small differences around $N_c=3$ indicate low sensitivity to this setting.

\subsection{Inference Efficiency}
\label{sec:supp_efficiency}

To examine the cost of taking explicit conditions, Table~\ref{tab:inference_time} compares the per-query inference time with and without the TCE and CQM.
Without them, the model takes the image and the text as the query, whereas CtrlCIR additionally takes the conditions.
Taking the conditions as explicit inputs increases the time from 25.27 to 34.89\,ms per query, an increase of 9.62\,ms.
This overhead comes from the frozen text encoder, the MLP of the TCE, and the cross-attention layer of the CQM, and it includes a forward pass of the text encoder since the sentence embedding is not cached in this measurement.
Moreover, the candidate representations do not depend on the text or the conditions, so they are precomputed offline, as described in Section~4.4 of the main paper.
At retrieval time, only the query is encoded and matched against the stored candidates, so the cost of the condition modules is independent of the gallery size.
CtrlCIR thus adds only a fixed per-query overhead while providing explicit control over the conditions.

\begin{table}[t]
    \centering
    \footnotesize
    \setlength{\tabcolsep}{6pt}
    \renewcommand{\arraystretch}{1.1}
    \caption{Inference time per query of CtrlCIR with and without the TCE and CQM, which are the only additional modules for the conditions.}
    \label{tab:inference_time}
    \begin{tabular}{@{}lcc@{}}
        \toprule
        Method & TCE+CQM & Time (ms/query) \\
        \midrule
        -                       & $\times$     & 25.27 \\
        \midrule
        \textbf{CtrlCIR (Ours)} & $\checkmark$ & 34.89 \\
        \bottomrule
    \end{tabular}
\end{table}

\section{Network Details of TCE and CQM}
\label{sec:supp_network}

This section describes how the TCE converts the conditions and the text into condition tokens and how the CQM uses them to modulate the learnable queries. All embeddings are $d=768$ dimensional, the batch dimension is omitted, and the number of condition tokens is $N_c=3$ unless otherwise noted.

\subsection{Text-aware Condition Encoder}
The TCE converts the three conditions and the modification text into $N_c$ condition tokens. Each condition is represented by the sum of an axis embedding $u_a\in\mathbb{R}^{d}$ and a state embedding $s_{a,c_a}\in\mathbb{R}^{d}$ for axis $a\in\{A,O,B\}$. Every axis has its own pair $(s_{a,\mathrm{K}}, s_{a,\mathrm{C}})$, so the module holds three axis embeddings and six state embeddings, and the sum is normalized by a layer normalization $\mathrm{LN}$ shared by the three axes:
\begin{equation}
e_a = \mathrm{LN}\big(u_a + s_{a,c_a}\big).
\end{equation}

The modification text is encoded by a frozen BERT-base-uncased~\cite{devlin2019bert} as $E_t$. The token features excluding [CLS], [SEP], and padding are averaged and normalized by a separate layer normalization:
\begin{equation}
h_t = \mathrm{LN}\big(\mathrm{MeanPool}(E_t(t))\big).
\end{equation}
The three condition embeddings and the sentence embedding are concatenated into a $4d=3072$ dimensional vector and passed through an MLP:
\begin{equation}
H_c = \mathrm{MLP}\big(\mathrm{Concat}(e_A, e_O, e_B, h_t)\big).
\end{equation}
The MLP consists of three linear layers, $3072\!\rightarrow\!256\!\rightarrow\!256\!\rightarrow\!N_c d$, with GELU activations after the first two layers and no activation, residual connection, or dropout after the last. For $N_c=3$ the output dimension is 2304, and it is reshaped to $H_c\in\mathbb{R}^{N_c\times d}$. Each output token is thus a function of all three conditions and the text.

\subsection{Condition-guided Query Modulator}
The CQM modulates the $M=32$ learnable query tokens $Q\in\mathbb{R}^{M\times d}$ with the condition tokens $H_c$ using one cross-attention layer~\cite{vaswani2017attention} with a residual connection. The main paper writes the cross-attention as $\mathrm{CrossAttn}(Q,H_c,H_c)$, which in the implementation includes layer normalization of its inputs:
\begin{equation}
Q' = Q + \alpha\,\mathrm{CrossAttn}\big(\mathrm{LN}_q(Q),\,\mathrm{LN}_m(H_c),\,\mathrm{LN}_m(H_c)\big),
\end{equation}
where $\mathrm{LN}_q$ and $\mathrm{LN}_m$ are separate layer normalizations for the query tokens and the condition tokens, and the scale $\alpha=0.1$ is fixed. CrossAttn is a multi-head attention layer with 8 heads and 96 dimensions per head, without dropout. In each head $h$, the query tokens attend to the condition tokens as
\begin{equation}
O_h = \mathrm{softmax}\!\Big(\frac{Q_h K_h^{\top}}{\sqrt{96}}\Big)V_h,
\end{equation}
where $Q_h$, $K_h$, and $V_h$ are linear projections of $\mathrm{LN}_q(Q)$ and $\mathrm{LN}_m(H_c)$. The attention map of each head is $M\times N_c$ and the softmax is taken over the condition tokens, so each query token can weight the condition tokens differently. The head outputs are concatenated and passed through an output projection, which is initialized to zero so that training starts from $Q'=Q$. The CQM has no additional self-attention or feed-forward layer.

The $M$ modulated query tokens $Q'$ are fed to the Q-Former~\cite{li2023blip2} together with the visual features of the reference image and the tokens of the modification text. The text thus enters the Q-Former directly in addition to its sentence embedding $h_t$ used in the TCE.

\section{Additional Qualitative Results}
\label{sec:supp_qualitative}

This section shows how the retrieved targets change with the conditions and compares CtrlCIR with baselines given the verbalized conditions on existing benchmarks.

\subsection{Controllability}
\begin{figure*}[p]
    \centering
    \includegraphics[width=\textwidth]{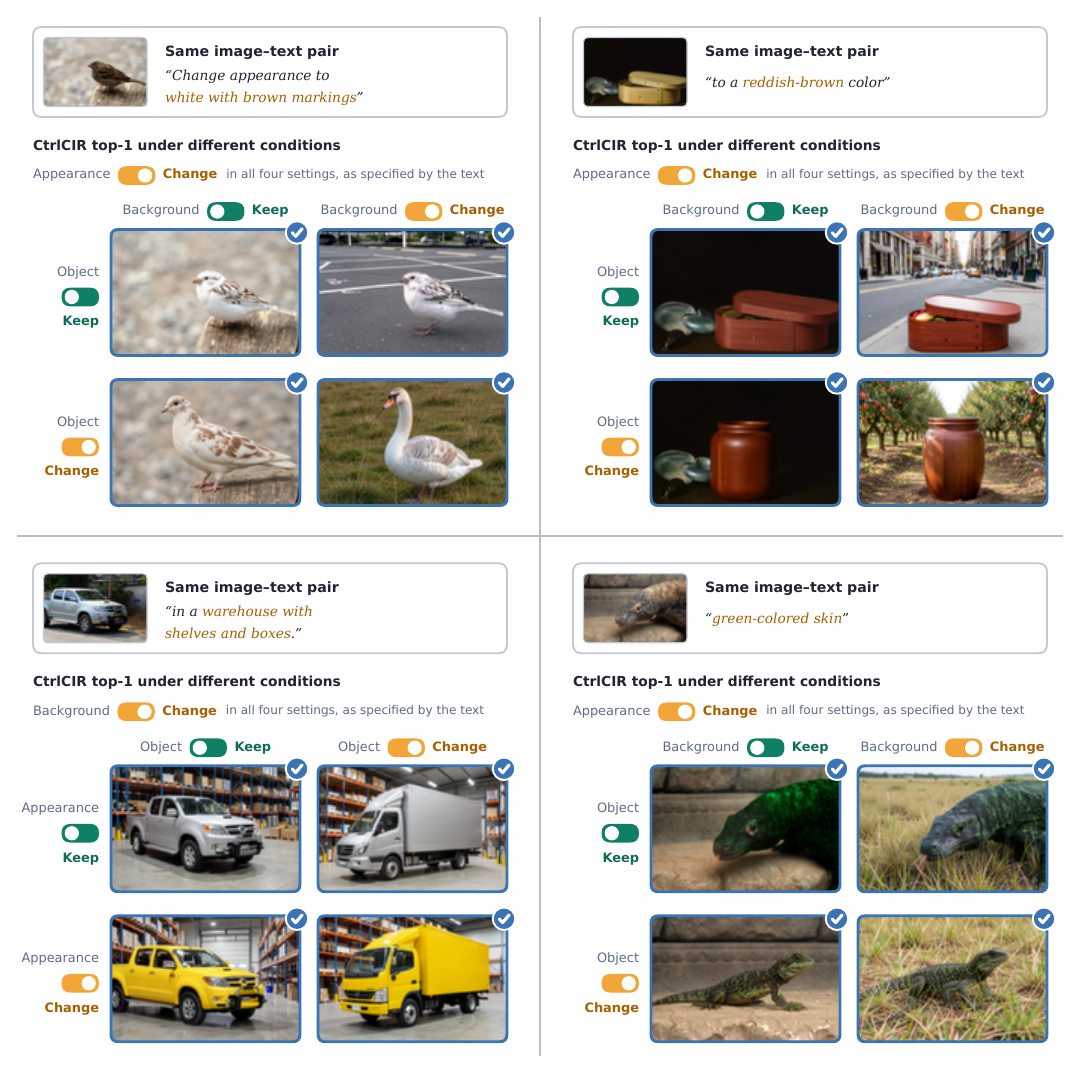}
    \caption{Additional top-1 retrieval results of CtrlCIR on the CondCIR evaluation set for a given reference image and modification text under different conditions. Blue borders mark ground-truth targets.}
    \label{fig:supp_controllability}
\end{figure*}

To further examine whether retrieval follows the conditions, Figure~\ref{fig:supp_controllability} shows additional top-1 results of CtrlCIR for a given reference image and modification text under different conditions. In every example, all retrieved targets satisfy the modification text, while the elements that the text does not mention change with the conditions: an element marked K is retained from the reference, and an element marked C is replaced. These results indicate that a single model resolves one query into different user intents, as described in Section 5.4 of the main paper.

\subsection{Qualitative Results on Other Benchmarks}
\begin{figure*}[p]
    \centering
    \includegraphics[width=\textwidth]{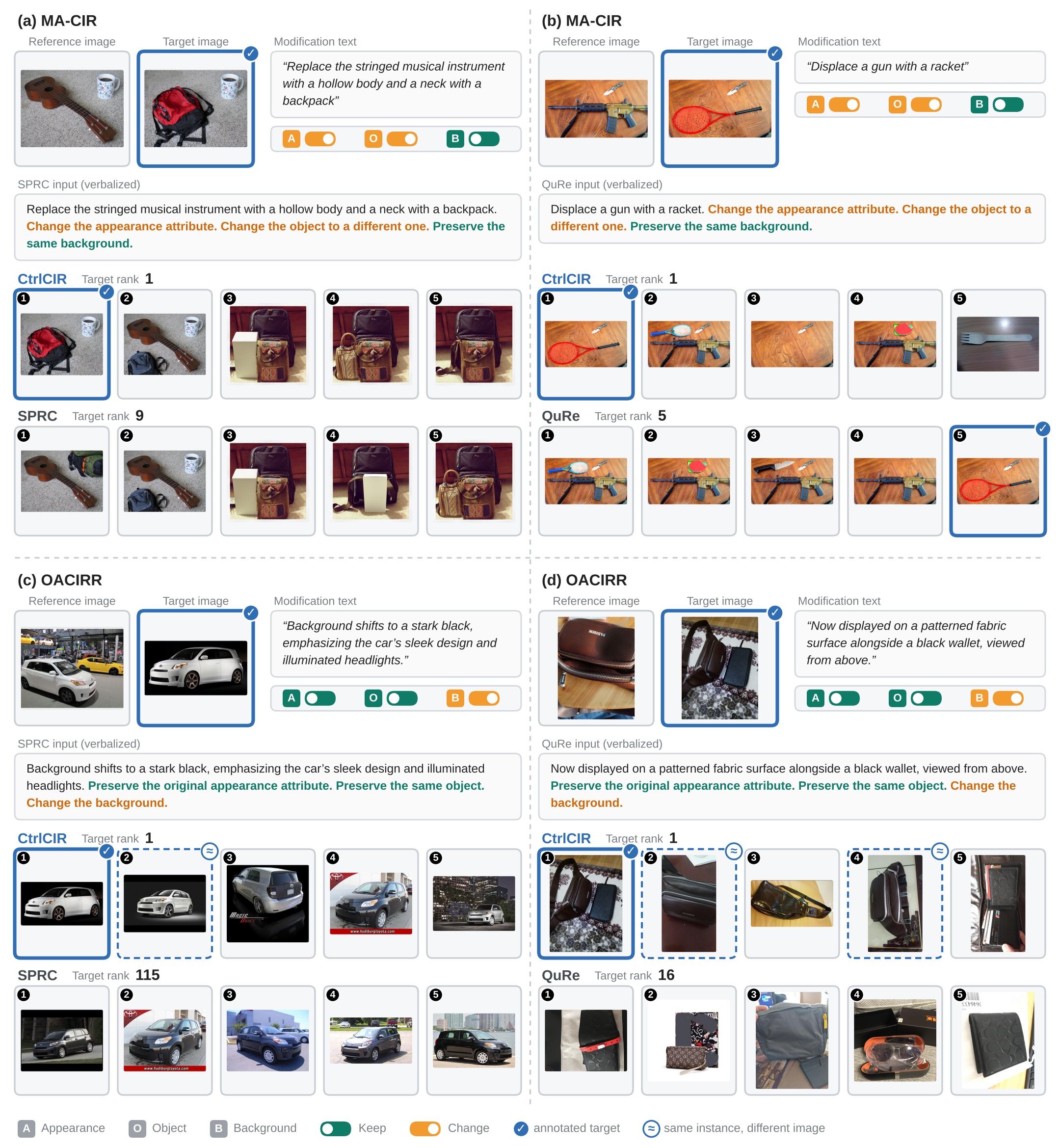}
    \caption{Additional qualitative comparison of CtrlCIR, SPRC~\cite{bai2024sprc}, and QuRe~\cite{kwak2025qure} on MA-CIR~\cite{byun2025macir} and OACIRR~\cite{yang2026referential}. SPRC and QuRe are trained on CondCIR$_{\mathrm{T}}$ and receive the derived conditions verbalized and appended to the benchmark text at evaluation, whereas CtrlCIR takes them as explicit inputs.}
    \label{fig:supp_qualitative}
\end{figure*}

To examine whether the advantage of explicit conditions also holds on existing benchmarks, Figure~\ref{fig:supp_qualitative} compares CtrlCIR with SPRC~\cite{bai2024sprc} and QuRe~\cite{kwak2025qure} on MA-CIR~\cite{byun2025macir} and OACIRR~\cite{yang2026referential}. SPRC and QuRe are trained on CondCIR$_{\mathrm{T}}$, and at evaluation the conditions derived by the VLM, as described in Section~\ref{sec:supp_cond}, are verbalized in the format of CondCIR$_{\mathrm{T}}$ and appended to the benchmark text, whereas CtrlCIR takes the same conditions as explicit inputs. All three models follow the modification text, but SPRC and QuRe often modify an element that should be preserved or preserve one that should be modified, whereas CtrlCIR satisfies the text and the conditions together, which is consistent with the quantitative results in the main paper.

\section{Condition Derivation Details}
\label{sec:supp_cond}

Existing CIR benchmarks provide no conditions, so we derive them with a VLM~\cite{bai2025qwen3vl}, which uses the target image when it is available. The derived conditions are given to CtrlCIR as explicit inputs and converted into the sentences of CondCIR$_{\mathrm{T}}$, as described in Section~\ref{sec:supp_condt}, for the baselines. This section describes the prompt, accuracy, and examples of the derivation.

\subsection{Prompt}
Figure~\ref{fig:prompt_derivation} shows the prompt, which assigns K or C to the appearance, object, and background axes in two modes. The axes are defined as in the Planner prompt. With the target image, the VLM decides for each axis whether the target preserves or modifies the element relative to the reference, given the modification text. K requires exactly the same element, so a different one of the same category or scene type counts as C. Without the target image, as for the CIRR~\cite{liu2021image} test set and the evaluation in Section~\ref{sec:supp_notarget}, the VLM decides from the reference image and the text alone whether the text asks to modify each axis, and it sets an axis to K if the text does not determine it. These conditions therefore add no information about the target.

For each C axis, the VLM also extracts the exact destination-state span from the text. It never extracts source descriptions or paraphrases and never adds words inferred from the images, and it returns null when no valid span exists, without changing the condition. The output is a JSON with the state, the span, and a short visual audit of the reference and the target for each axis, where the audit is null without the target image. Only the states are used as conditions, while the spans and audits make it easy to check why an axis is judged as modified.

\subsection{Accuracy}
To check the reliability of the derivation, we compare its predictions with the annotated conditions of 10,000 samples from the CondCIR training set, whose conditions are known from the construction pipeline. The VLM receives the reference image, the target image, and the modification text, as for the benchmarks with target images, and its predictions match the annotated conditions with an accuracy of 97.6\%. This indicates that the conditions are reliable when both images are available. The measurement is made on CondCIR, whose targets are generated images, and does not cover the mode without a target image, whose effect on the final results is examined in Section~\ref{sec:supp_notarget}.

\subsection{Examples}
\begin{figure*}[p]
    \centering
    \includegraphics[width=0.8\textwidth]{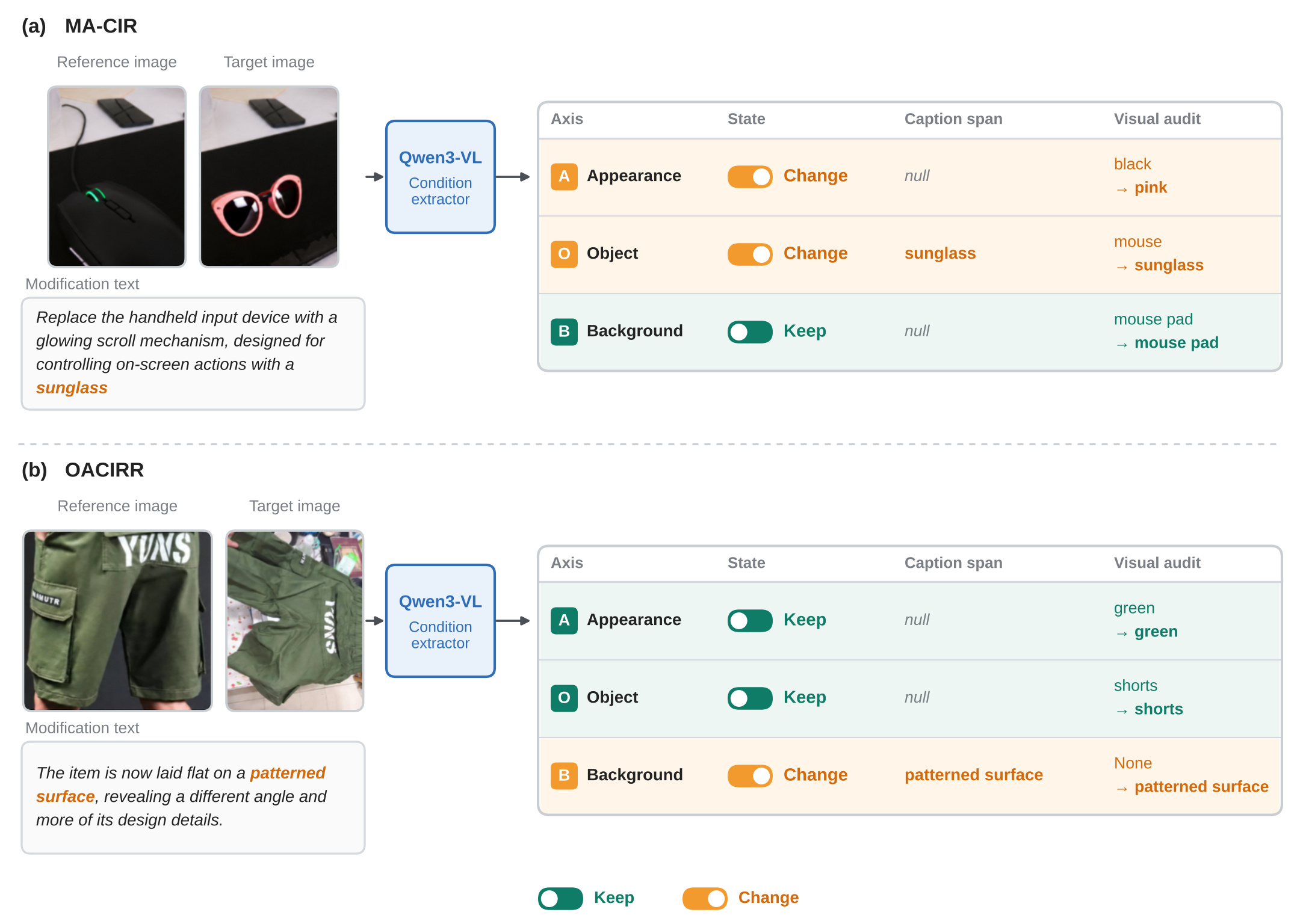}
    \caption{Condition derivation examples on MA-CIR~\cite{byun2025macir} and OACIRR~\cite{yang2026referential}.  The VLM predicts the state of each axis (A: appearance, O: object, B: background), the destination-state text span, and a visual audit.}
    \label{fig:derivation_macir}
\end{figure*}

\begin{figure*}[p]
    \centering
    \includegraphics[width=0.8\textwidth]{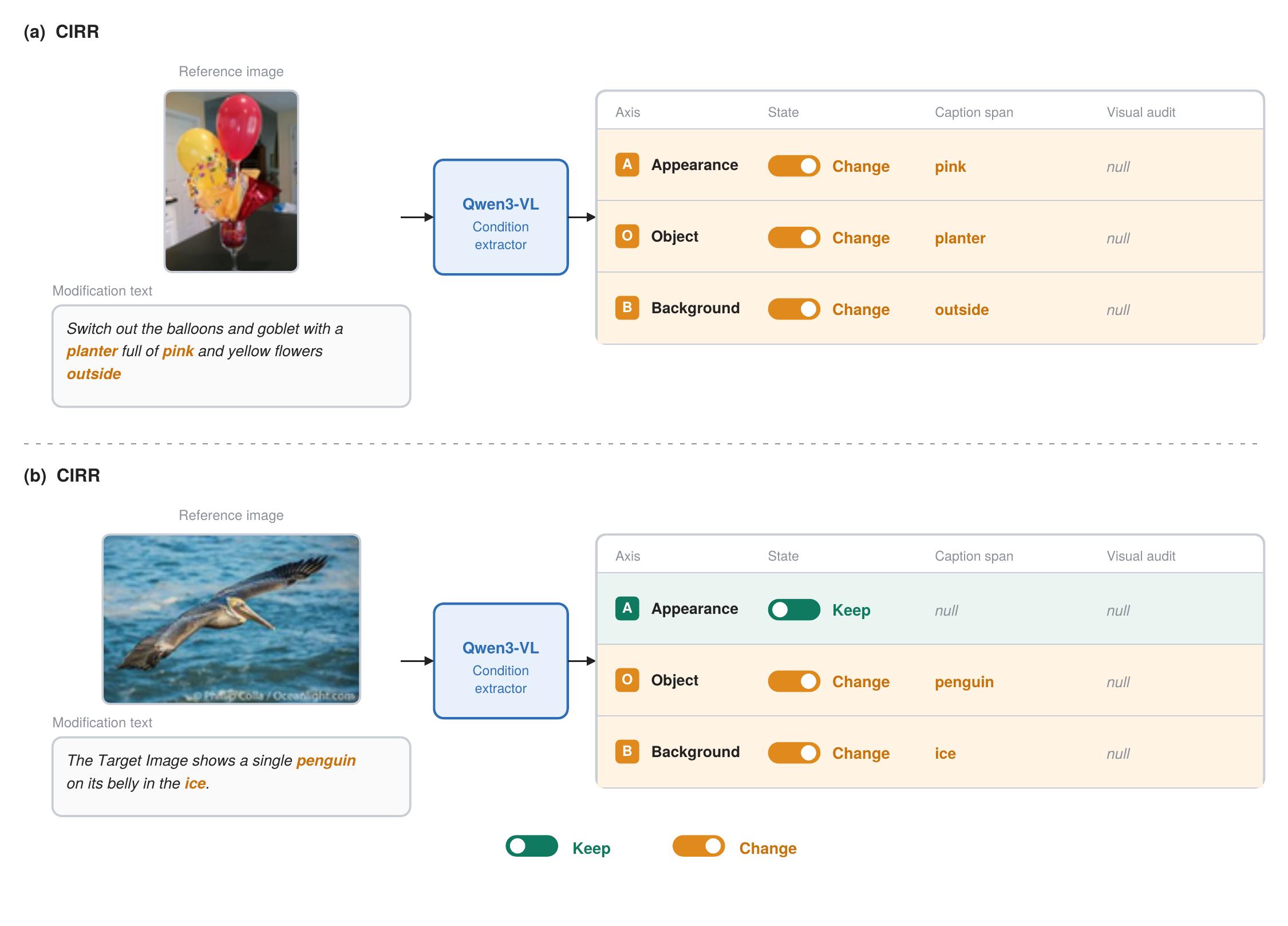}
    \caption{Condition derivation example on CIRR~\cite{liu2021image}, where no target image is available and the VLM relies on the reference image and the caption.}
    \label{fig:derivation_cirr}
\end{figure*}

Figure~\ref{fig:derivation_macir} shows examples on MA-CIR~\cite{byun2025macir} and OACIRR~\cite{yang2026referential}, where the target image is available, and Figure~\ref{fig:derivation_cirr} shows two examples on CIRR~\cite{liu2021image}, where it is not. With the target image, the VLM compares it with the reference and assigns K or C to each axis, together with the destination span extracted from the caption and a visual audit. Without it, the VLM relies on the reference image and the caption, and assigns C only to the axes that the caption requests or implies to change.

\section{Construction Prompts}
\label{sec:supp_prompts}

\begin{figure*}[p]
    \centering
    \includegraphics[width=0.7\textwidth]{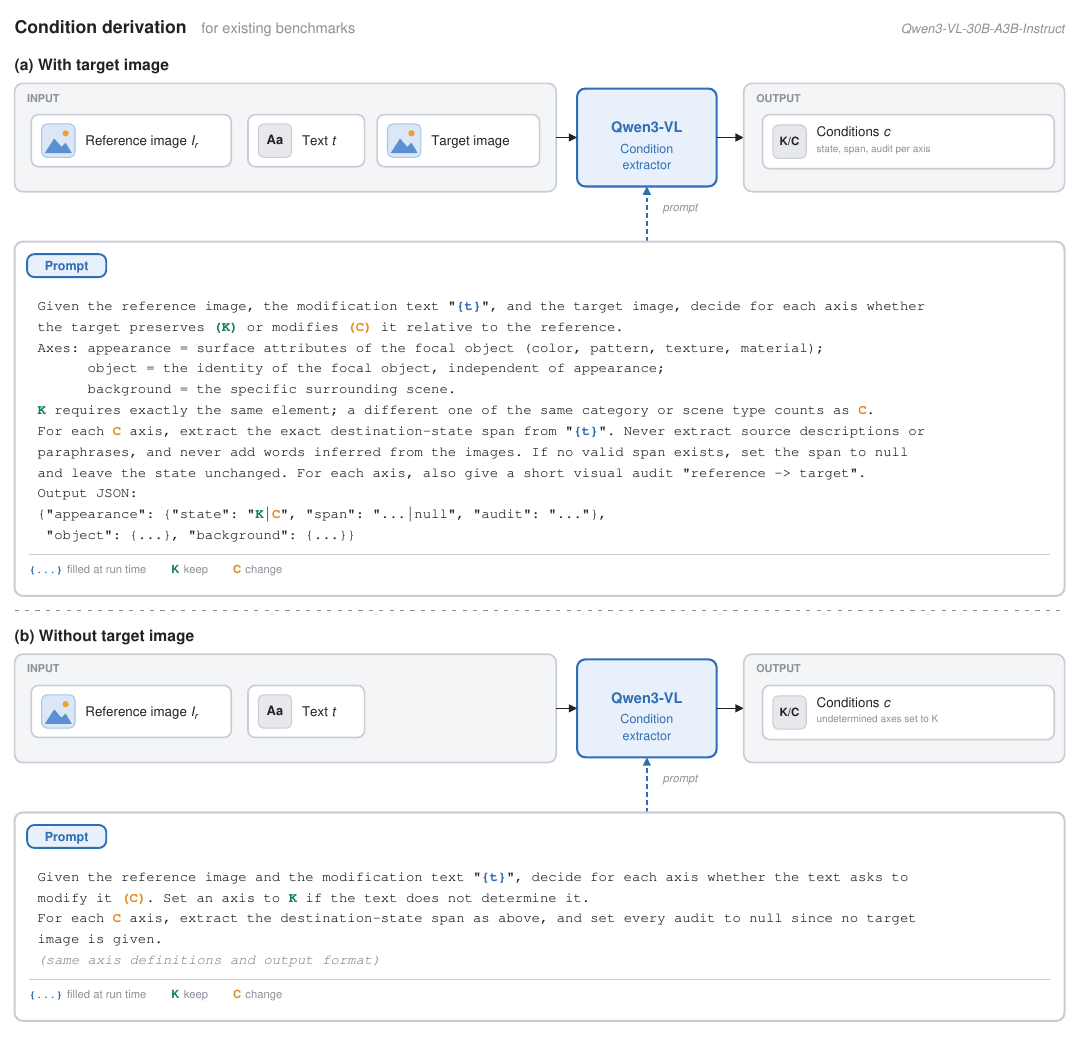}
    \caption{Prompt used to derive conditions for existing benchmarks in two modes, with and without the target image, for the evaluation of CtrlCIR.}
    \label{fig:prompt_derivation}
\end{figure*}

This section shows the prompts used to construct CondCIR, where items in braces are filled in at run time. Qwen3-VL~\cite{bai2025qwen3vl} serves as the Planner, Captioner, and Verifier, and FLUX.2-klein~\cite{bfl2026flux2klein} serves as the diffusion model. The prompts follow the order of the pipeline, and the output of each step is passed to the following steps. Figure~\ref{fig:prompt_derivation} shows the prompt for existing benchmarks, as described in Section~\ref{sec:supp_cond}.

\subsection{Reference Analysis and Target Generation}
\begin{figure*}[p]
    \centering
    \includegraphics[width=0.8\textwidth]{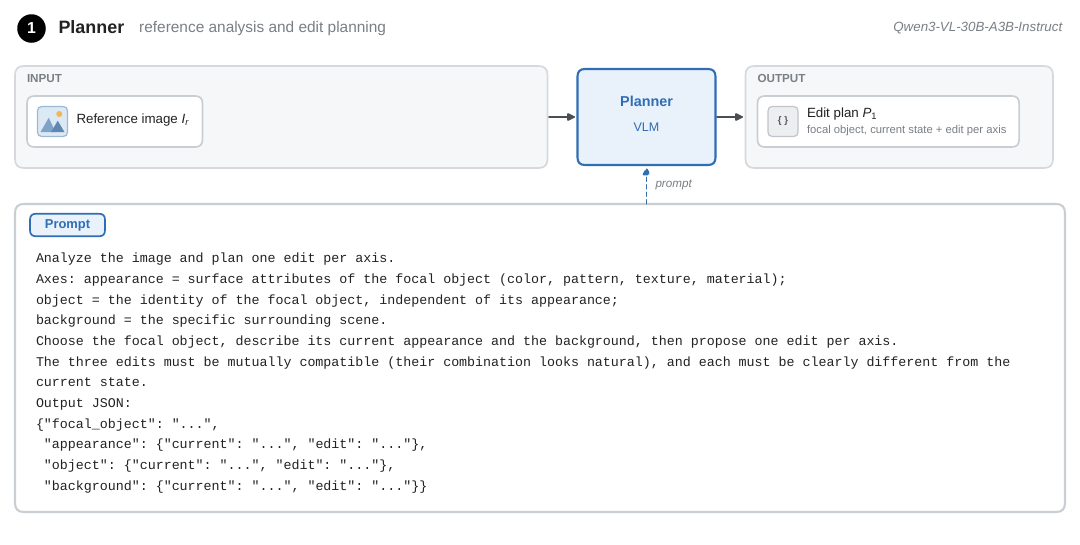}
    \caption{Prompt used for the Planner in the reference analysis of CondCIR construction. It returns a JSON plan with the focal object and one edit per axis.}
    \label{fig:prompt_planner}
\end{figure*}

\begin{figure*}[p]
    \centering
    \includegraphics[width=0.8\textwidth]{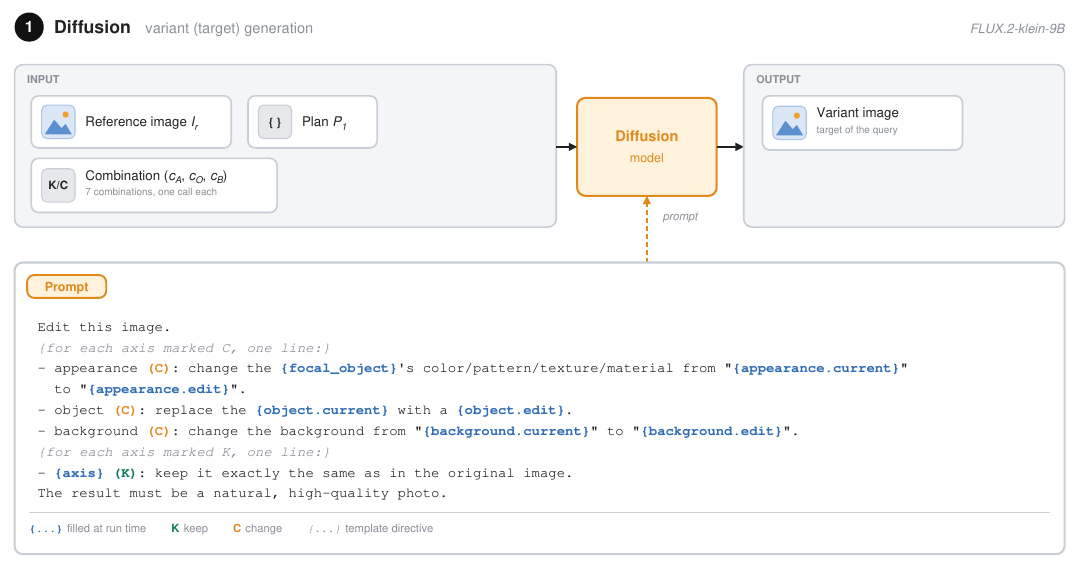}
    \caption{Prompt used for the diffusion model in the variant generation of CondCIR construction. The plan's edits are applied to the axes marked C, and the axes marked K are kept.}
    \label{fig:prompt_diffusion1}
\end{figure*}

Figure~\ref{fig:prompt_planner} shows the prompt of the Planner, which analyzes the reference along the appearance, object, and background axes and returns a JSON plan with the focal object and, for each axis, its current state and one edit. The edits must be compatible with one another and clearly different from the current state. The plan is passed to the diffusion model, whose prompt is shown in Figure~\ref{fig:prompt_diffusion1}. The diffusion model is called once for each of the seven condition combinations, where the axes marked C are edited according to the plan and the axes marked K are instructed to stay exactly the same as in the reference.

\subsection{Condition-aware Query Construction}
\begin{figure*}[p]
    \centering
    \includegraphics[width=0.8\textwidth]{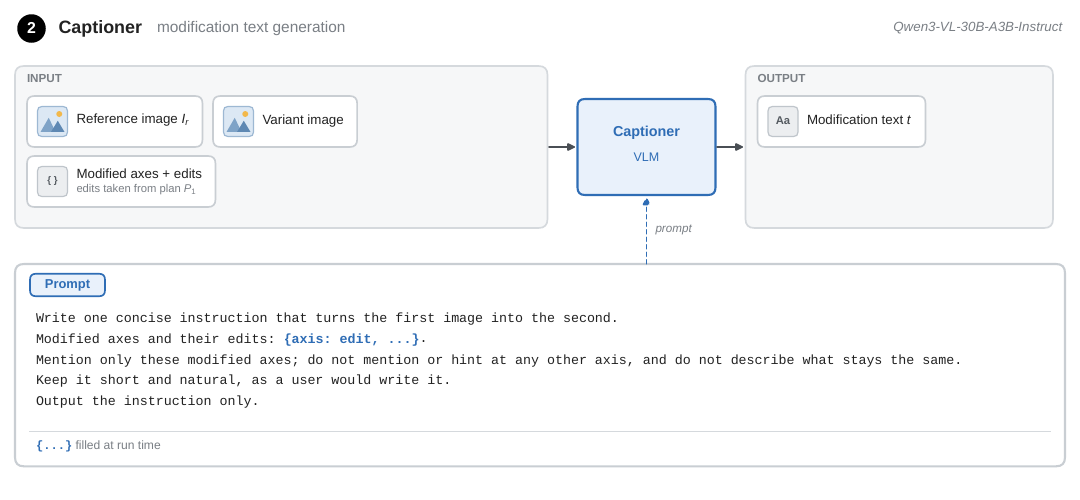}
    \caption{Prompt used for the Captioner in the query construction of CondCIR. It receives only the edits of the axes modified in the variant.}
    \label{fig:prompt_captioner}
\end{figure*}

Figure~\ref{fig:prompt_captioner} shows the prompt of the Captioner, which receives the reference, a generated variant, and the plan's edits of the axes that the variant modifies, and writes one concise instruction that mentions only these axes. The edits of the unmodified axes are not given, so the text neither mentions nor hints at them. Pairing a text with variants follows the rule in Section 3.2.2 of the main paper, which Figure~\ref{fig:supp_query_generation} illustrates, and needs no prompt.

\subsection{Multi-target Expansion}
\begin{figure*}[p]
    \centering
    \includegraphics[width=0.8\textwidth]{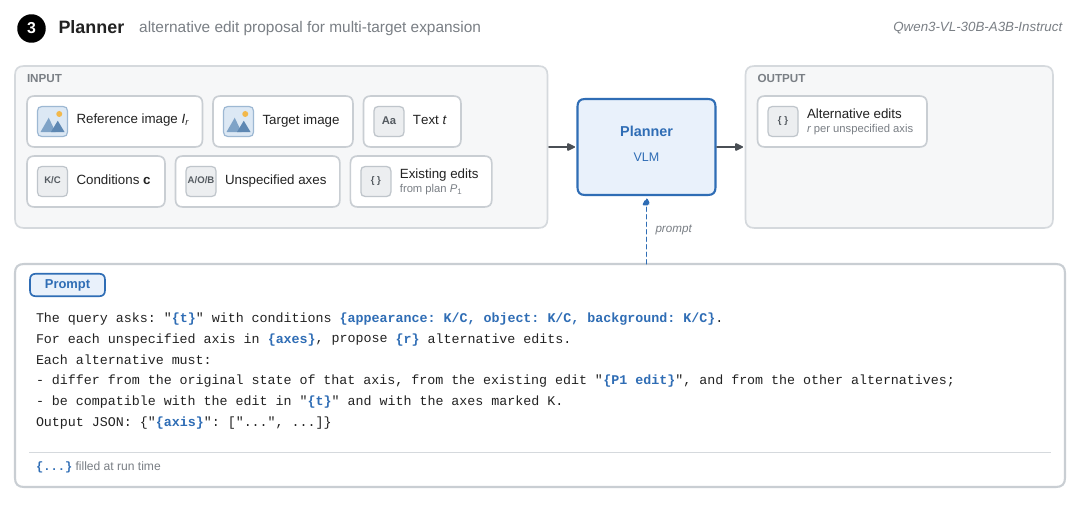}
    \caption{Prompt used for the Planner in the multi-target expansion of CondCIR. The alternatives must differ from the plan's edit of the reference analysis.}
    \label{fig:prompt_planner3}
\end{figure*}

\begin{figure*}[p]
    \centering
    \includegraphics[width=0.8\textwidth]{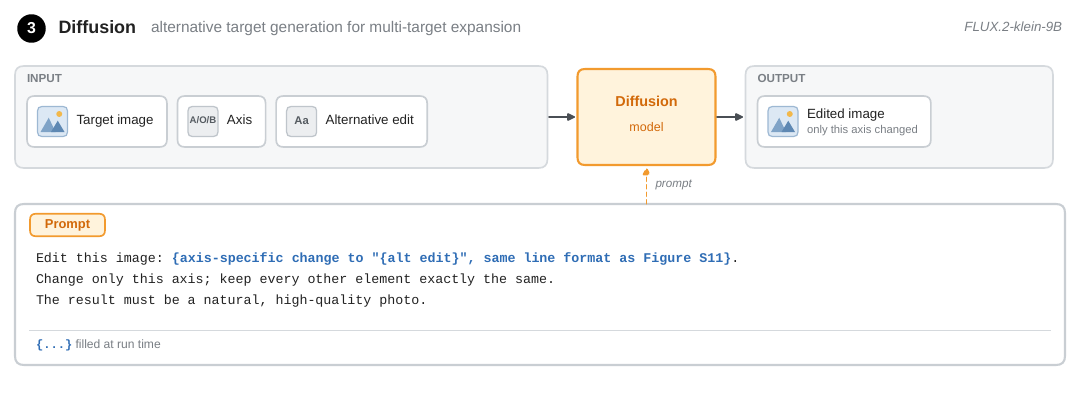}
    \caption{Prompt used for the diffusion model in the multi-target expansion of CondCIR. Only the selected axis of the target is edited.}
    \label{fig:prompt_diffusion3}
\end{figure*}

For a query with unspecified changes, the Planner, whose prompt is shown in Figure~\ref{fig:prompt_planner3}, receives the reference image, the target image, the text, the conditions, and the plan's edit of each unspecified axis, and proposes $r=3$ alternative edits per axis. The alternatives must differ from the reference state, from the plan's edit, and from one another, and remain compatible with the text and the axes marked K. Excluding the plan's edit prevents duplicates of the existing target. The diffusion model, whose prompt is shown in Figure~\ref{fig:prompt_diffusion3}, applies each alternative independently to the target of the query, editing only that axis and keeping every other element the same.

\subsection{Quality Filtering}
\begin{figure*}[p]
    \centering
    \includegraphics[width=0.8\textwidth]{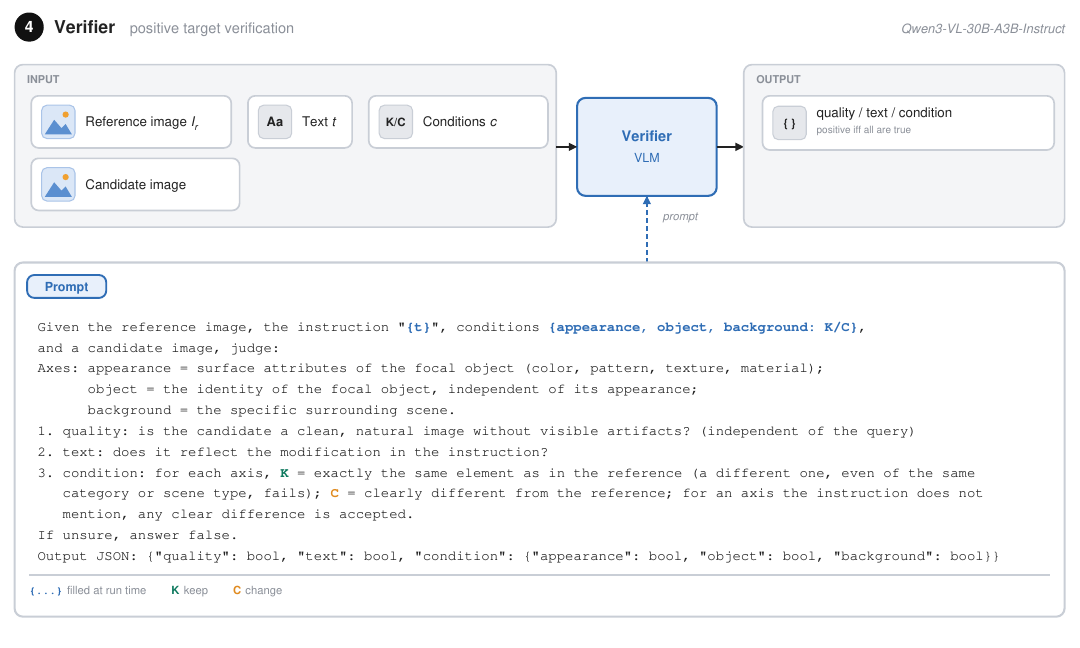}
    \caption{Prompt used for the Verifier in the quality filtering of CondCIR.}
    \label{fig:prompt_verifier}
\end{figure*}

Figure~\ref{fig:prompt_verifier} shows the prompt of the Verifier, which receives the reference, the text, the conditions, and a candidate image, without being told which query the candidate was generated for. It judges image quality, which is independent of the query, as well as textual alignment and the condition of each axis, with the same axis definitions as the Planner. K requires exactly the same element as in the reference, and C requires a clear difference, where any clear difference is accepted for an axis that the text does not mention. The Verifier answers false when it is unsure, and a candidate becomes a positive only if all checks pass.

{
    \small
    \bibliographystyle{ieeenat_fullname}
    \bibliography{main}
}


\clearpage

